%% file: main.tex
\documentclass[10pt,twocolumn,letterpaper]{article}

\usepackage[pagenumbers]{cvpr}   %

\input{preamble}

\definecolor{cvprblue}{rgb}{0.21,0.49,0.74}
\usepackage[pagebackref,breaklinks,colorlinks,allcolors=cvprblue]{hyperref}

\def\confName{CVPR}
\def\confYear{2027}

\title{Materialist: From Baked Appearance to Editable 3D Assets}

\author{%
  Xin Yang\textsuperscript{1,*}\quad Yixin Zhu\textsuperscript{1,2,*}\quad
  Xin Huang\textsuperscript{1}\quad Jiawei Lu\textsuperscript{1}\\
  Yifei Feng\textsuperscript{1}\quad Jinglin Liang\textsuperscript{1}\quad
  Chunchao Guo\textsuperscript{1,\textdagger}\\[0.4em]
  \textsuperscript{1}Tencent Hunyuan\qquad \textsuperscript{2}Nanjing University\\
  {\small \textsuperscript{*}Equal contribution.\qquad
          \textsuperscript{\textdagger}Corresponding author.}%
}

\begin{document}
\twocolumn[{%
\renewcommand\twocolumn[1][]{#1}%
\maketitle
\begin{center}
  \centering
  \includegraphics[width=\textwidth]{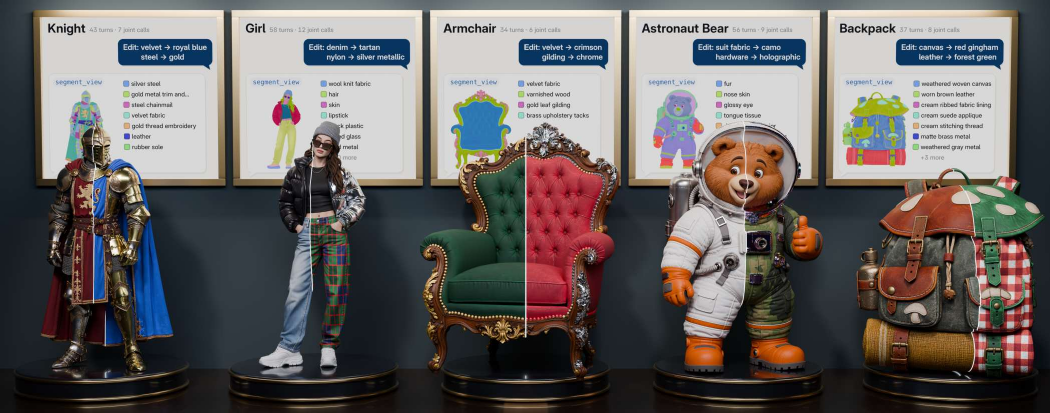}
  \captionof{figure}{Our agent workflow segments an asset into material regions that support local editing according to the tasks. Each asset is split down the middle: the left half keeps the original material, and the right half shows the requested edits, including recoloring, PBR changes, and procedural patterns. Each frame records the agent's segmentation and editing request.}
  \label{fig:teaser}
\end{center}
}]

\input{sec/0_abstract}    
\input{sec/1_intro}
\input{sec/2_related}
\input{sec/3_method}
\input{sec/4_experiment}
\input{sec/5_conclusion}

\clearpage
\input{sec/6_llm}
{
    \small
    \bibliographystyle{ieeenat_fullname}
    \bibliography{main}
}

\clearpage\appendix\setcounter{figure}{0}\setcounter{table}{0}\renewcommand{\thefigure}{S\arabic{figure}}\renewcommand{\thetable}{S\arabic{table}}\renewcommand{\theHfigure}{supp.\arabic{figure}}\renewcommand{\theHtable}{supp.\arabic{table}}\section*{Supplementary Material}\input{sec/X_suppl}\end{document}

%% file: preamble.tex
\usepackage{booktabs}
\usepackage{colortbl}
\usepackage{multirow}
\usepackage{graphicx}
\usepackage{threeparttable}

\newcommand{\mypara}[1]{\noindent{\bf#1}}
\newsavebox{\leftcol}
\newsavebox{\rightcolA}
\newsavebox{\rightcolB}
\newlength{\floatrowht}
\newsavebox{\leftcap}
\newsavebox{\tabmeasureA}
\newsavebox{\tabmeasureB}
\newlength{\tabstretchlen}
\makeatletter
\newcommand{\setarraystretchto}[1]{\edef\arraystretch{\strip@pt\dimexpr#1\relax}}
\makeatother

\definecolor{myred}{RGB}{255,179,179}
\definecolor{myorange}{RGB}{255,217,179}
\newcommand{\reducedstrut}{\vrule width 0pt height .9\ht\strutbox depth .9\dp\strutbox\relax}
\newcommand{\sota}[1]{%
  \begingroup
  \setlength{\fboxsep}{0pt}%
  \colorbox{myred}{\reducedstrut#1\/}%
  \endgroup
}
\newcommand{\subsota}[1]{%
  \begingroup
  \setlength{\fboxsep}{0pt}%
  \colorbox{myorange}{\reducedstrut#1\/}%
  \endgroup
}

\newcommand{\vI}{\ensuremath{\mathbf{I}}}  %

%% file: sec/0_abstract.tex
\begin{abstract}
Native 3D generators now produce detailed textured meshes within minutes, yet their baked texture maps capture appearance but lack structure.
In production, assets must be organized into distinct material regions so that artists can edit or replace them individually.
Converting a generated asset into such a region-structured asset requires three coupled decisions: \emph{what} surface components to separate and at which granularity, \emph{where} each lies on the mesh, and \emph{how} it should be shaded.
Feed-forward segmentation and material assignment address individual stages; our focus is their coupling through task-dependent local revision.
In our six-asset pilot, general-purpose coding agents solve this with frontier closed-source vision-language models (VLMs) by writing their own labeling code, but open-source backbones are generally slower and less accurate, with one failing to produce valid output.
To resolve this dilemma, we propose equipping the agent workflow with a highly specialized, narrow capability to segment the regions specified by point--text prompts in a single rendered view.
To deliver this capability, we fine-tune SAM~3.1 with a dense competition head into a promptable material segmenter that decodes all prompted materials jointly into mutually exclusive masks, whose granularity is set by the prompts, and train it on automatically generated point--mask pairs together with public material and part datasets.
An agent harness built around this segmenter delegates segmentation and multi-view geometry to tools, so that the VLM only makes semantic decisions.
On a benchmark of 99 artist-authored TexVerse assets with ground-truth material regions, our method achieves an oracle mIoU of 0.732, compared with 0.636 for the strongest 3D part segmenter, while producing fewer than half as many regions, and it scales to generated assets with millions of faces.
With open-source VLMs, our harness matches the quality of general coding agents driven by closed-source VLMs while reducing time by 4.7$\times$ and tokens by 6.8$\times$ relative to the same VLMs in stock Codex.
\end{abstract}

%% file: sec/1_intro.tex
\section{Introduction}
\label{sec:intro}

Games, film and virtual reality all depend on large numbers of 3D assets.
Native 3D generators now turn a prompt into a detailed mesh within seconds to minutes~\cite{zhang2024clay,xiang2025trellis,zhao2025hunyuan3d20,li2025step1x3d,hunyuan2025hunyuan3d21,xiang2025trellis2}.
Paired with texture generators~\cite{yu2024texgen,huang2025material}, they deliver geometry together with baked material maps.
However, these assets capture appearance but not structure.
A production asset is organized into material regions, each of which can be edited or replaced by a library material on its own, whereas a local change to baked maps requires regenerating them.
Converting generated assets into production assets remains largely manual, since artists still divide the surface into regions and assign a material to each.
Automating region-structured material authoring is therefore a key missing step toward scaling 3D content creation.

This workflow, supported by tools such as Substance Painter, is region-centric.
Artists decide \emph{what} each surface component is and at which granularity to treat it, \emph{where} it lies on the mesh, and \emph{how} it should be shaded, and iterate locally until the asset matches their intent.
Automating it is difficult for two reasons.
First, each decision is hard on its own.
\emph{What} has no fixed answer, since parts and materials lack a direct correspondence. One part may carry several materials and one material may span many parts, and the appropriate granularity changes with the task.
\emph{Where} requires task-dependent material regions, a different target from material estimation on PBR assets in ABO~\cite{collins2022abo}.
Native 3D segmenters~\cite{liu2025partfield,ma2025p3sam,zhu2026partsam,li2026segvigen} are also feed-forward, offering few handles for iterative, local revisions.
Predicting regions in rendered views instead leverages easier-to-obtain data and strong segmenters~\cite{kirillov2023sam,carion2025sam3}, yet leaves the 3D result to be assembled from partial and conflicting observations.
Second, the three decisions are coupled. The appropriate region granularity depends on the intended edit, and shading often reveals that previous region boundaries are wrong.
A pipeline that settles these decisions once and in sequence therefore cannot reliably produce structured assets.

\begin{figure}[t]
  \centering
  \includegraphics[width=\linewidth]{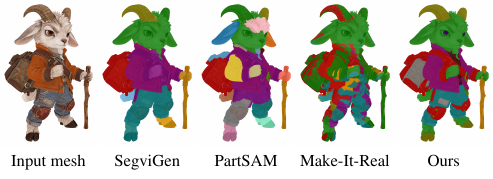}
  \caption{Material segmentation comparison.
  SegviGen~\cite{li2026segvigen} and PartSAM~\cite{zhu2026partsam} follow geometric parts in this comparison.
  Make-It-Real~\cite{fang2024makeitreal} produces fragmented regions in the shown examples.
  Our agent selects regions, verifies them on the mesh and revises where needed.
  }
  \label{fig:intro_compare}
\end{figure}

\begin{figure}[t]
    \centering
    \includegraphics[width=\linewidth]{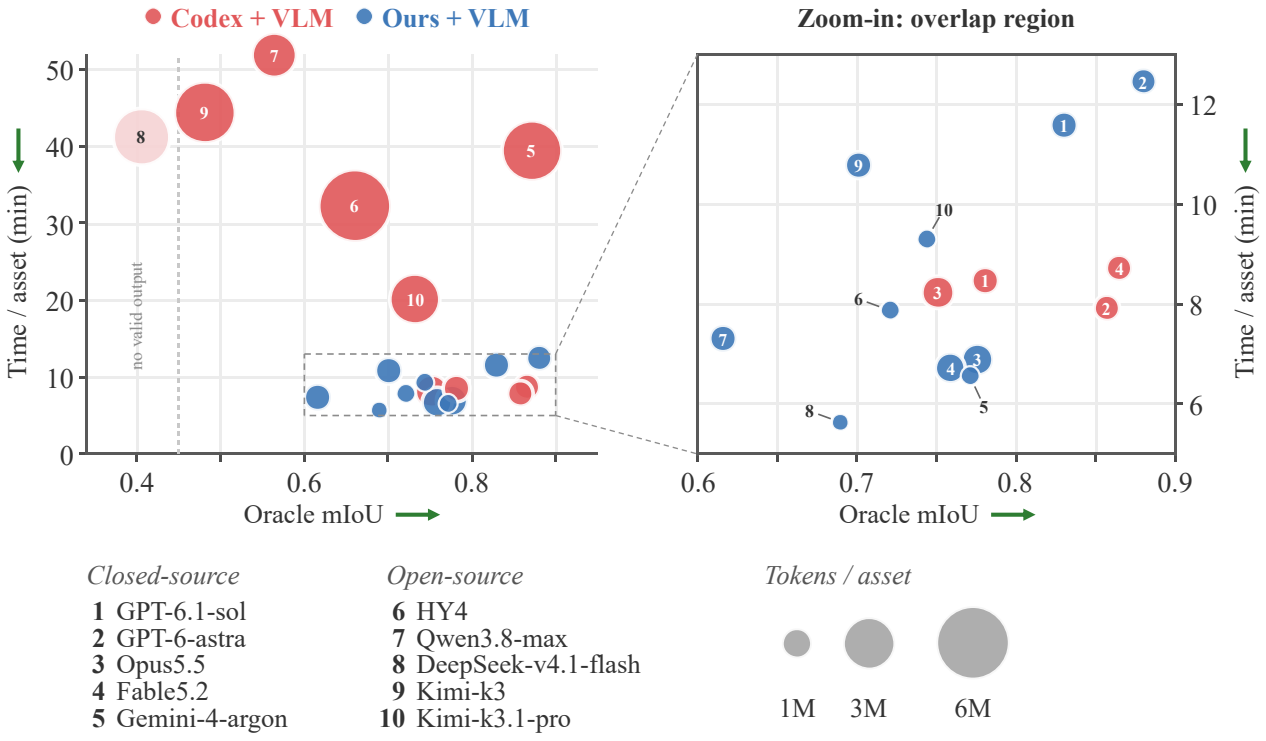}
    \caption{Stock Codex (left) versus our harness (right) across ten VLM backbones on the six-asset pilot. Each bubble is one backbone (key below), placed by oracle mIoU ($\rightarrow$ better) and time per asset ($\downarrow$ better), with area proportional to tokens per asset. Codex is slower and generally less accurate with open-source backbones (DeepSeek-v4.1-flash yields no valid output); ours is more robust across backbones.}
    \label{fig:codex_vs_ours}
\end{figure}

Existing methods address different subsets of these decisions. Texture generators focus on appearance, region-based material assignment~\cite{fang2024makeitreal,zhang2024mapa,xu2025gaussianproperty} associates materials with decomposed regions, and 3D part segmentation~\cite{yang2024sampart3d,liu2025partfield,ma2025p3sam,zhu2026partsam,li2026segvigen} extracts parts. Our focus is the coupling between these stages: the intended edit determines the region granularity, and shading feedback triggers local revisions. \cref{fig:intro_compare} illustrates why geometric parts and material regions need not coincide.
VLM agents~\cite{huang2024blenderalchemy,li2025vlmaterial} reason well about which material to use, but their edits apply to whole objects, existing material slots, or regions carved out by heuristics.
General-purpose coding agents, such as Codex~\cite{openai2025codex}, go further.
Given a mesh and its albedo atlas, they inspect renderings, write their own geometry, UV and color rules, label every face and revise after viewing the result, without any segmentation model.
Our six-asset pilot study (\cref{fig:codex_vs_ours}) shows that frontier closed-source backbones perform strongly, whereas open-source backbones are slower and generally less accurate, with one failing to produce valid output.
Cost is the second obstacle: four of the five closed-source models need under 9 minutes and 1.2M tokens per asset, whereas the open-source models need 20--52 minutes and 2.2--5.8M tokens.
The agent spends most of its turns reimplementing pixel-level and multi-view geometric work as ad-hoc color rules, which are slow to get right and cannot separate materials that share a color, and weaker backbones often fail to converge.

To resolve this dilemma, we equip the agent workflow with a single narrow learned capability rather than replacing the entire pipeline.
Deciding what to segment depends on the task and cannot be fixed at training time, so a native 3D material segmenter with a fixed granularity is both data-starved and the wrong target.
By contrast, segmenting a specified region from a rendered view given a few labeled points is a well-posed 2D skill learnable from scalable data.
We learn only this skill and leave every task-dependent decision to reasoning.
Pixel-level segmentation and multi-view geometry are delegated to tools, so the agent only makes short semantic decisions and no longer has to write and debug its own labeling code, which is why a weaker open-source backbone can suffice.
Concretely, we fine-tune SAM~3.1~\cite{carion2025sam3}\footnote{SAM~3.1 release, March 27, 2026: \url{https://github.com/facebookresearch/sam3/blob/main/RELEASE_SAM3p1.md}. Object Multiplex: SAM~3 v2, Appendix~H.} on 223K 2D annotations into a single-view material segmenter whose granularity is controlled by the prompt.
An agent selects the components and their granularity, chooses the views and prompt points, and verifies each result, while the mesh geometry keeps the predictions consistent across views.
It carries out the whole workflow on one shared representation of the asset: a component hierarchy for \emph{what}, region bindings on the mesh for \emph{where}, and appearance recipes for \emph{how}.
Because every tool reads and writes this representation, an error revealed by rendering the assigned materials triggers a local re-segmentation that rebuilds only the dependent bindings, so regions outside the edit remain unchanged (\cref{fig:teaser}).

We construct a benchmark of 99 artist-authored assets from TexVerse~\cite{zhang2025texverse}, whose ground-truth material regions are derived from the artists' material slots, and achieve the highest oracle mIoU (0.732 over 0.636 of PartSAM~\cite{zhu2026partsam}) among the 3D-native and 2D-lifting approaches.
We also build a set of generated assets with 2 million mesh faces, which our approach handles whereas other methods struggle to segment meaningful parts due to unstable geometry.
With open-source backbones, our workflow reaches the quality of general coding agents driven by closed-source models while reducing time by 4.7$\times$ and tokens by 6.8$\times$ relative to the same backbones in stock Codex. 

In summary, our contributions are:
\begin{itemize}
  \item an agent workflow that delegates segmentation and geometry to tools so that open-source backbones approach closed-source quality at a fraction of the cost, outperforming 3D-native and 2D-lifting approaches on 99 TexVerse assets and on high-polygon assets;
  \item a single-view, prompt-controllable material segmenter fine-tuned from SAM~3.1, showing that only a small 2D capability needs to be learned;
  \item applications built on these regions, including local re-segmentation and intent-driven material assignment that edits only the targeted region.
\end{itemize}

%% file: sec/2_related.tex
\section{Related Work}
\label{sec:related}

\begin{figure*}[t]
  \centering
  \includegraphics[width=\linewidth]{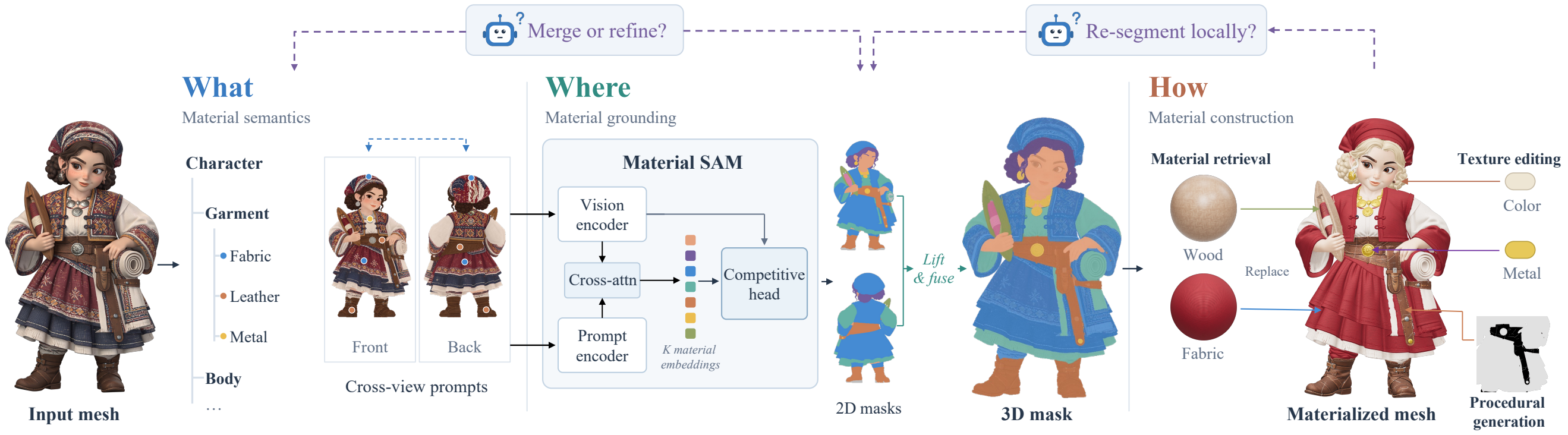}
  \caption{Overview of our workflow. The agent reads the rendered asset and makes three coupled decisions on one shared state (\cref{sec:method_overview}).
  \emph{What}: it builds a material hierarchy and places point prompts on the rendered views, keeping them consistent across views through 3D anchors.
  \emph{Where}: our material segmenter, the only learned module, predicts mutually exclusive masks for all prompted materials in one pass, and mesh geometry lifts and fuses them into regions on the surface.
  \emph{How}: each region receives an appearance recipe of texture edits, retrieved library materials and procedural effects.
  Merging, local refinement and cross-level revision keep the three decisions consistent.}
  \label{fig:pipeline}
\end{figure*}

\mypara{3D texture and material generation.}
Text-driven texturing inpaints rendered views with 2D diffusion models~\cite{richardson2023texture,chen2023text2tex,zeng2024paint3d} or learns diffusion in UV space~\cite{yu2024texgen}. PBR generation uses optimization~\cite{zhang2024dreammat}, multi-view diffusion~\cite{huang2025material,he2025materialmvp,hunyuan2025hunyuan3d21,zhu2026muma}, visual autoregressive models~\cite{fei2025pacture}, or feed-forward regression with octree-aligned 3D Gaussians~\cite{xiong2025texgaussian}.
For material reconstruction, MatSpray~\cite{langsteiner2026matspray} fuses 2D PBR predictions into 3D Gaussians with neural refinement, while MatMart~\cite{wu2026matmart} predicts materials for observed views and progressively generates them for unobserved views.
These methods produce PBR appearance rather than task-dependent material regions and are complementary shading backends for our workflow.

\mypara{Region-based material assignment.}
These methods decompose the object and assign materials to the resulting regions.
Make-It-Real~\cite{fang2024makeitreal} retrieves SVBRDFs from a material library for parts recognized by GPT-4V, MaPa~\cite{zhang2024mapa} generates segment-wise procedural material graphs, and GaussianProperty~\cite{xu2025gaussianproperty} attaches physical properties to 3D Gaussians from SAM masks.
Our focus is different: region extraction is coupled to the intended edit, and material assignment can trigger a local revision of the regions.

\mypara{Material segmentation.}
In 2D, OpenSurfaces~\cite{bell2013opensurfaces}, MINC~\cite{bell2015minc} and DMS~\cite{upchurch2022dms} annotate photographs with material labels, and Materialistic~\cite{sharma2023materialistic} selects all pixels sharing the material of a query pixel.
The Segment Anything family~\cite{kirillov2023sam,ravi2025sam2,carion2025sam3} offers promptable segmentation with points, boxes or noun phrases, but its masks follow object and part boundaries rather than material boundaries.
None of these models lets a prompt choose the level in a part--material hierarchy.
We train a single-view segmenter that takes point and text prompts for several materials jointly and returns mutually exclusive masks at the granularity implied by the prompts. Consistency in 3D is enforced by the agent and the mesh geometry rather than learned.

\mypara{3D part segmentation.}
PartNet~\cite{mo2019partnet} provides hierarchical part annotations for 3D shapes.
Zero-shot methods lift 2D predictions into 3D~\cite{liu2023partslip,yang2024sampart3d}, while PartField~\cite{liu2025partfield} and P3-SAM~\cite{ma2025p3sam} learn feed-forward part features or segmenters natively in 3D.
Parts and materials lack a direct correspondence. ABO~\cite{collins2022abo} benchmarks material estimation on PBR assets, whereas our target is a task-dependent decomposition into material regions.
This motivates our split between a learned 2D segmenter and an agent that lifts its output to 3D.

\mypara{LLM, VLM and coding agents.}
Language agents compose 3D scenes by writing procedural code~\cite{sun20253dgpt,hu2024scenecraft}, and BlenderAlchemy~\cite{huang2024blenderalchemy} and VLMaterial~\cite{li2025vlmaterial} edit or generate procedural materials with VLM feedback, but their edits apply to whole objects, existing material slots, or regions carved out by heuristics.
Coding agents such as Codex~\cite{openai2025codex} equip a model with a shell, a Python interpreter and an image viewer. They can label every face of a mesh by writing color, UV and spatial rules without any segmentation model, but spend many turns reimplementing pixel-level and multi-view geometry as ad-hoc rules (\cref{sec:exp_results}).
Our harness instead provides these operations as tools on a shared component tree, so that the VLM only makes semantic decisions.

%% file: sec/3_method.tex
\section{Method}
\label{sec:method}

Given a textured mesh $\mathcal{M}$ and a task (\eg annotating all materials, or restyling one garment), we turn $\mathcal{M}$ into a region-structured asset by deciding \emph{what} to segment, \emph{where} it lies on the surface, and \emph{how} each region should look (\cref{fig:pipeline}).
We introduce the fixed representation shared by these decisions (\cref{sec:method_overview}), the agent workflow (\cref{sec:method_agent}), the single view material segmenter (\cref{sec:method_segmenter}), and appearance assignment (\cref{sec:method_how}).

\subsection{Overview}
\label{sec:method_overview}

\mypara{Shared representation.}
All decisions read and write one asset state $\mathcal{A} = (\mathcal{T}, B, \mathcal{R})$.
\emph{What} is a hierarchy $\mathcal{T}$ of objects, components and material regions, whose leaves $\mathcal{L}(\mathcal{T})$ are the segmentation classes at the current granularity.
\emph{Where} is a binding $B: \Omega \rightarrow \mathcal{L}(\mathcal{T})$ over the surface domain $\Omega$ of the original asset.
\emph{How} is a set of appearance recipes $\mathcal{R}$, one per region to be shaded.

\mypara{Segmenter.}
The only learned component is a single-view segmenter $f_\theta$, which maps a rendered view and $K$ point--text prompts $(P_k, t_k)_{k=1}^{K}$ to a label map
\begin{equation}
  Y_v = f_\theta\big(\vI_v, \{(P_k, t_k)\}_{k=1}^{K}\big) \in \{0, 1, \dots, K\}^{H \times W},
  \label{eq:segmenter}
\end{equation}
in which the $K$ materials compete for every pixel and $0$ marks background or unclaimed pixels.
The prompts carry both the class names and their level in $\mathcal{T}$, so the agent sets the granularity by choosing what to prompt (\cref{sec:method_segmenter}).

\subsection{Agent Workflow}
\label{sec:method_agent}
We devise an agent workflow rather than a single forward pass, whether native 3D or lifted from 2D, because a single pass leaves three issues open.
First, a single pass fixes \emph{what} to segment at training time, whereas the materials and their granularity depend on the asset and the task.
Second, it resolves the whole asset at one global resolution, so small or thin regions such as trims, text and decals are easily missed or absorbed by their neighbors.
Third, its output is final: errors become visible only on the mesh, after inspection or shading, and a single pass cannot revise the affected region alone.
We therefore place our segmenter in a closed loop driven by an agent, a VLM that inspects the asset, issues the prompts, checks the result on the mesh and revises it locally where it fails.
The agent acts only through tools that provide the geometric operations a 2D segmenter lacks (lifting, reprojection, multi-view fusion and re-rendering), while every decision is an argument of its calls.
The workflow has three stages: global segmentation, task-adaptive merging and selective refinement.

\mypara{Global segmentation.}
We render six orthographic views of the asset.
The agent inspects them, declares the hierarchy $\mathcal{T}$, and places a few points for each leaf on each view.
Each point is lifted to the surface as a 3D anchor and reprojected into the other views, where it flags likely omissions and conflicts.
All leaves prompted in a view are segmented jointly by \cref{eq:segmenter}, and the label maps are fused on $\Omega$.
A surface sample $x$ receives one vote from every view $v$ in which it is visible, weighted by its incidence $w_v(x) = |\mathbf{n}(x) \cdot \mathbf{r}_v|$,
\begin{equation}
  s_k(x) = \sum_{v} w_v(x)\, \mathbb{1}\big[Y_v(\pi_v(x)) = k\big], \quad k \in \mathcal{L}(\mathcal{T}),
  \label{eq:fusion}
\end{equation}
and $B(x) = \operatorname*{arg\,max}_k s_k(x)$ if the maximum is positive and unique, and unknown otherwise.
The fusion tool reports unknown and conflicting surface, showing the agent where the result needs revision.

\mypara{Task-adaptive merging.}
The agent adapts the granularity to the task by merging leaves that are unreliable or need not be separated. A merge takes the union of the fused labels, so the outer boundary is unchanged, and it is reversible.

\mypara{Selective refinement.}
Only the targets the task requires are refined. The agent re-renders a few zoomed views that observe the target well, so that small or thin regions receive enough pixels, and segments them as above.
The result is fused by \cref{eq:fusion} only inside the target region $W = \{x : B(x) = \text{target}\}$ and only into its permitted children, leaving the rest of the asset unchanged.
The same local refinement serves revisions raised by later decisions. When a rendered material assignment reveals a wrong region, the agent refines it and rebuilds only the recipes bound to it.
Surface that no view observes remains unknown. An optional material-label completion algorithm assigns it a material from the surrounding labeled surface while keeping all labeled faces unchanged; details are given in the supplementary material.

\begin{table*}[t]
  \centering
  \caption{Quantitative comparison on the TexVerse benchmark.
  All metrics are visible-pixel weighted and averaged over assets.
  ``$@K$'' merges baseline regions to match the region count of our method per asset; ``$@K_{\text{tree}}$'' cuts PartField's own clustering tree at $K$.
  Semantic scores are reported only for methods that produce material names.
  The \protect\sota{best} and \protect\subsota{second-best} results in each column are highlighted.}
  \label{tab:main_results}
  \footnotesize
  \setlength{\tabcolsep}{4pt}
  \begin{tabular}{@{}l cc cc c c@{}}
    \toprule
    Method & Sem Acc & Sem mIoU & Oracle Acc & Oracle mIoU & Slot Compl. & \#Regions \\
    \midrule
    PartSAM~\cite{zhu2026partsam}              & --    & --    & \sota{0.966} & \subsota{0.636} & 0.720 & 22.6 \\
    PartSAM$@K$                                 & --    & --    & 0.929 & 0.479 & 0.793 & 9.8  \\
    PartField~\cite{liu2025partfield}           & --    & --    & 0.960 & 0.592 & 0.738 & 16.7 \\
    PartField$@K$                               & --    & --    & 0.934 & 0.486 & 0.793 & 9.9  \\
    PartField$@K_{\text{tree}}$                 & --    & --    & 0.942 & 0.559 & 0.843 & 10.2 \\
    P3-SAM~\cite{ma2025p3sam}                   & --    & --    & 0.929 & 0.522 & 0.751 & 14.8 \\
    P3-SAM$@K$                                  & --    & --    & 0.906 & 0.462 & 0.792 & 8.6  \\
    SegviGen~\cite{li2026segvigen}              & --    & --    & 0.860 & 0.375 & 0.853 & 6.5  \\
    SegviGen$@K$                                & --    & --    & 0.857 & 0.364 & \subsota{0.861} & 5.7  \\
    \midrule
    Make-It-Real~\cite{fang2024makeitreal}      & \subsota{0.609} & \subsota{0.187} & 0.798 & 0.289 & 0.779 & 5.3  \\
    Majority vote                               & 0.718 & 0.171 & --    & --    & --    & --   \\
    \midrule
    Ours                                        & \sota{0.808} & \sota{0.542} & \subsota{0.964} & \sota{0.732} & \sota{0.878} & 10.3 \\
    \bottomrule
  \end{tabular}
\end{table*}

\subsection{Single-View Material Segmenter}
\label{sec:method_segmenter}

\mypara{Model.}
We build on the detector of SAM~3.1~\cite{carion2025sam3}, which accepts point and text prompts.
The image is encoded once, and the $K$ prompts are decoded in parallel into mask logits $z_k(p)$. We freeze the image and text encoders and fine-tune the remaining modules (about 20M parameters).
Decoded independently, the masks may overlap or leave holes. Following DCR-SAM~\cite{liao2026dcrsam}, we add a lightweight dense competition head. At every pixel $p$, the $K$ material tokens and a learnable background token attend to each other and predict residual logits,
\begin{equation}
  \ell_k(p) = z_k(p) + \Delta_k(p), \qquad \ell_0(p) = b + \Delta_0(p),
  \label{eq:competition}
\end{equation}
and the label is $Y(p) = \operatorname*{arg\,max}_{k \in \{0, \dots, K\}} \ell_k(p)$.
The materials thus compete for every pixel, yielding mutually exclusive masks without holes. The head's output layer is zero-initialized, so before training it reduces to taking the strongest material if its logit is positive.

\begin{figure}[t]
  \centering
  \includegraphics[width=\linewidth]{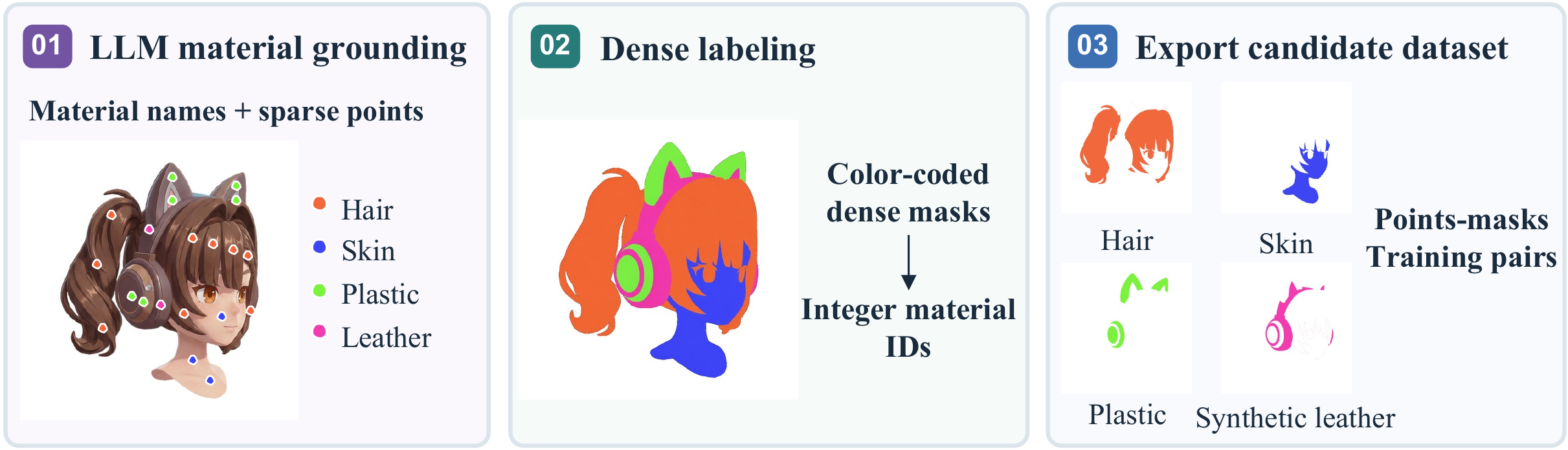}
  \caption{Data engine for generating training pairs. A 3D asset is rendered from multiple views. An LLM places named points on each visible material, and an image generation model paints a flat label image with a fixed palette. Palette decoding and silhouette alignment produce the final point--mask pairs.}
  \label{fig:data_engine}
\end{figure}

\mypara{Data.}
Rendered assets with material labels are scarce, so we generate point--mask pairs automatically (\cref{fig:data_engine}).
We render 3D assets from multiple views, and an LLM (GPT-5.6) places one point on each local region of every visible material together with its name.
An image generation model (GPT-Image-2.5) paints a flat label image of the rendering in which each material takes a fixed palette color, which we decode by nearest palette color (ambiguous pixels are unknown) and align to the rendered silhouette.
The decoded label map, not the LLM, is the final authority: each point takes the class under it, and all pixels of that class form its target mask.
From 16{,}745 images of 7{,}249 objects, this yields 43{,}946 material targets.
We further train on DMS~\cite{upchurch2022dms}, which provides dense material labels on real photographs, and PACO-LVIS~\cite{ramanathan2023paco}, whose object, part and part-material annotations teach the segmenter to follow the hierarchy level given in the prompt.

\mypara{Training.}
The loss is a pixel-wise cross-entropy over the background and the $K$ queried materials, a soft Dice loss, and an auxiliary binary cross-entropy (weight 0.2) on the independent base logits $z_k$, which keeps single-material predictions calibrated.
We train at an input resolution of 2016 pixels with AdamW, using a learning rate of $2\times10^{-5}$ for the SAM modules and $5\times10^{-4}$ for the competition head.
Each image is queried with up to 12 materials, and with probability 0.3 only a random subset of them, so that the segmenter sees a varying number of competitors; further details are in the supplementary.

\begin{figure*}[t]
  \centering
  \includegraphics[width=\linewidth]{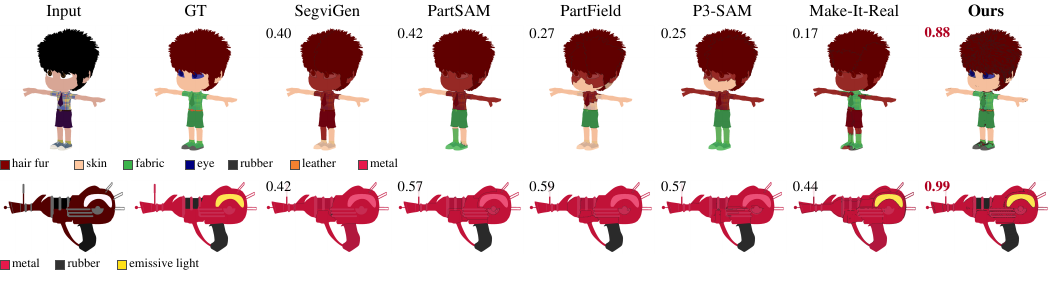}
  \caption{Qualitative comparison on the TexVerse benchmark.
  We report the per-asset oracle mIoU; the best value per row is in bold.}
  \label{fig:qualitative_texverse}
\end{figure*}

\subsection{From Regions to Appearance}
\label{sec:method_how}

Once regions are bound, appearance is edited per region.
Given an intent, the agent first checks whether the current $\mathcal{T}$ and $B$ are fine enough and refines them otherwise (\cref{sec:method_agent}). It then writes a recipe for each target region from three kinds of operation.
\emph{Texture editing} keeps the original maps and changes only their statistics (recoloring, metallic and roughness).
\emph{Material retrieval} replaces the region by a tileable PBR material from a library such as MatSynth~\cite{vecchio2024matsynth}, matched by material name, texture patch and color statistics. The original maps are kept where no tileable counterpart exists (\eg skin, hair, eyes).
\emph{Procedural effects} stack weathering layers (rust, dirt, dust, scratches), emission or transparency on top, placed by surface geometry.
The recipe is baked only into the texels of the target region and previewed by rendering, with details in the supplementary.
A segmentation error revealed by the preview triggers the local refinement of \cref{sec:method_agent}, after which only the recipes bound to the revised region are rebuilt. Regions outside the edit keep their labels and original maps.

%% file: sec/4_experiment.tex
\section{Experiments}
\label{sec: experiments}

\begin{figure*}[t]
  \centering
  \newcommand{\codingagenttable}{%
    \resizebox{0.670\textwidth}{!}{%
    \setlength{\tabcolsep}{3pt}%
    \begin{tabular}{@{}c l cccc@{}}
    \toprule
    & & \multicolumn{4}{c}{Codex harness / Our harness} \\
    \cmidrule(lr){3-6}
    & VLM & Sem mIoU$\uparrow$ & Oracle mIoU$\uparrow$ & {\small Time$\downarrow$ (min)} & {\small Tokens$\downarrow$ (M)} \\
    \midrule
    \multirow{5}{*}{\rotatebox[origin=c]{90}{\small\textit{Closed-source}}} & GPT-6.1-SOL & \textcolor{cvprblue}{0.532}\,/\,0.445 & 0.781\,/\,\textcolor{cvprblue}{0.830} & \textcolor{cvprblue}{8.47}\,/\,11.58 & \textcolor{cvprblue}{0.783}\,/\,0.805 \\
    & GPT-6-astra & \textcolor{cvprblue}{0.603}\,/\,0.559 & 0.857\,/\,\textcolor{cvprblue}{0.880} & \textcolor{cvprblue}{7.92}\,/\,12.45 & \textcolor{cvprblue}{0.701}\,/\,0.733 \\
    & Opus5.5 & \textcolor{cvprblue}{0.596}\,/\,0.542 & 0.751\,/\,\textcolor{cvprblue}{0.776} & 8.25\,/\,\textcolor{cvprblue}{6.89} & 1.123\,/\,\textcolor{cvprblue}{1.086} \\
    & Fable5.2 & \textcolor{cvprblue}{0.679}\,/\,0.579 & \textcolor{cvprblue}{0.865}\,/\,0.759 & 8.72\,/\,\textcolor{cvprblue}{6.72} & \textcolor{cvprblue}{0.706}\,/\,1.030 \\
    & Gemini-4-argon & \textcolor{cvprblue}{0.650}\,/\,0.552 & \textcolor{cvprblue}{0.871}\,/\,0.771 & 39.50\,/\,\textcolor{cvprblue}{6.56} & 3.940\,/\,\textcolor{cvprblue}{0.398} \\
    \midrule
    \multirow{5}{*}{\rotatebox[origin=c]{90}{\small\textit{Open-source}}} & HY4 & 0.458\,/\,\textcolor{cvprblue}{0.495} & 0.660\,/\,\textcolor{cvprblue}{0.721} & 32.29\,/\,\textcolor{cvprblue}{7.87} & 5.821\,/\,\textcolor{cvprblue}{0.396} \\
    & Qwen3.8-max-0902 & 0.397\,/\,\textcolor{cvprblue}{0.446} & 0.564\,/\,\textcolor{cvprblue}{0.616} & 51.87\,/\,\textcolor{cvprblue}{7.30} & 2.226\,/\,\textcolor{cvprblue}{0.796} \\
    & DeepSeek-v4.1-flash & \textit{failed}\,/\,\textcolor{cvprblue}{0.428} & \textit{failed}\,/\,\textcolor{cvprblue}{0.690} & 41.29\,/\,\textcolor{cvprblue}{5.63} & 3.498\,/\,\textcolor{cvprblue}{0.320} \\
    & Kimi-k3 & 0.224\,/\,\textcolor{cvprblue}{0.481} & 0.481\,/\,\textcolor{cvprblue}{0.701} & 44.47\,/\,\textcolor{cvprblue}{10.79} & 4.114\,/\,\textcolor{cvprblue}{0.772} \\
    & Kimi-k3.1-pro & \textcolor{cvprblue}{0.542}\,/\,0.408 & 0.732\,/\,\textcolor{cvprblue}{0.744} & 20.15\,/\,\textcolor{cvprblue}{9.30} & 2.790\,/\,\textcolor{cvprblue}{0.412} \\
    \bottomrule
    \end{tabular}}}%
  \sbox{\leftcap}{%
  \begin{minipage}[t]{0.670\textwidth}
    \vspace{0pt}
    \centering
    \captionof{table}{General coding agents versus our harness on the six-asset remesh, albedo-only pilot. Values are Codex harness / Our harness; blue marks the better result (higher mIoU, lower time and tokens). \textit{failed} denotes exceeding the 6M output-token limit. Tokens count cumulative input plus output per asset in millions (M).}
    \phantomsection
    \label{tab:coding_agents}
  \end{minipage}}%
  \sbox{\rightcolA}{%
  \begin{minipage}[t]{0.310\textwidth}
    \vspace{0pt}
    \centering
    \captionof{table}{Recoloring diagnostic on ten fixed assets. PSNR/LPIPS measure non-target preservation; CLIP and $\Delta$ measure target similarity.}
    \phantomsection
    \label{tab:editing}
    \resizebox{\linewidth}{!}{%
    \setlength{\tabcolsep}{3pt}%
    \begin{tabular}{@{}l c c c c@{}}
      \toprule
      Method & PSNR$\uparrow$ & LPIPS$\downarrow$ & CLIP$\uparrow$ & $\Delta$$\uparrow$ \\
      \midrule
      Hunyuan3D-2.1 & 16.97 & 0.226 & \subsota{0.253} & \subsota{+0.025} \\
      VS3D & 14.00 & 0.324 & 0.244 & +0.016 \\
      TRELLIS.2 & \subsota{19.73} & \subsota{0.175} & 0.245 & +0.017 \\
      Ours & \sota{41.88} & \sota{0.052} & \sota{0.255} & \sota{+0.027} \\
      \bottomrule
    \end{tabular}}
  \end{minipage}}%
  \sbox{\rightcolB}{%
  \begin{minipage}[t]{0.310\textwidth}
    \vspace{0pt}
    \centering
    \captionof{table}{SAM~3.1 vs.\ our fine-tuned segmenter on 1{,}536 DMS validation images.}
    \phantomsection
    \label{tab:segmenter_dms}
    \resizebox{\linewidth}{!}{%
    \setlength{\tabcolsep}{3pt}%
    \begin{tabular}{@{}l cc cc@{}}
      \toprule
      & \multicolumn{2}{c}{$1008$} & \multicolumn{2}{c}{$2016$} \\
      \cmidrule(lr){2-3} \cmidrule(lr){4-5}
      Segmenter & mIoU$\uparrow$ & Unknown$\downarrow$ & mIoU$\uparrow$ & Unknown$\downarrow$ \\
      \midrule
      SAM~3.1 & 0.693 & 20.3\% & 0.715 & 15.2\% \\
      Ours    & \sota{0.838} & \sota{1.3\%} & \sota{0.872} & \sota{0.7\%} \\
      \midrule
      \#Materials & 1--2 & 3--4 & 5--6 & $\geq$7 \\
      \#Images    & 155 & 217 & 252 & 912 \\
      \midrule
      SAM~3.1 & 0.827 & 0.765 & 0.738 & 0.704 \\
      Ours    & \sota{0.946} & \sota{0.905} & \sota{0.891} & \sota{0.864} \\
      Gain    & $+0.119$ & $+0.140$ & $+0.153$ & $+0.160$ \\
      \bottomrule
    \end{tabular}}
  \end{minipage}}%
  \newcommand{\assembleleftcol}{%
    \sbox{\leftcol}{\begin{minipage}[t]{0.670\textwidth}\vspace{0pt}\centering
      \usebox{\leftcap}\par\usebox{\tabmeasureA}\end{minipage}}}%
  \sbox{\tabmeasureA}{\setarraystretchto{1pt}\codingagenttable}%
  \sbox{\tabmeasureB}{\setarraystretchto{1.3pt}\codingagenttable}%
  \assembleleftcol
  \setlength{\floatrowht}{\dimexpr\ht\rightcolA+\dp\rightcolA+\ht\rightcolB+\dp\rightcolB+8pt\relax}%
  \ifdim\floatrowht>\dimexpr\ht\leftcol+\dp\leftcol\relax
    \setlength{\tabstretchlen}{\dimexpr 1pt + \numexpr 19661*\dimexpr\floatrowht-\ht\leftcol-\dp\leftcol+0.5pt\relax
      /\dimexpr\ht\tabmeasureB+\dp\tabmeasureB-\ht\tabmeasureA-\dp\tabmeasureA\relax\relax sp\relax}%
    \sbox{\tabmeasureA}{\setarraystretchto{\tabstretchlen}\codingagenttable}%
    \assembleleftcol
  \fi
  \ifdim\floatrowht<\dimexpr\ht\leftcol+\dp\leftcol\relax
    \setlength{\floatrowht}{\dimexpr\ht\leftcol+\dp\leftcol\relax}%
  \fi
  \usebox{\leftcol}\hfill
  \begin{minipage}[t][\floatrowht][t]{0.310\textwidth}
    \vspace{0pt}
    \usebox{\rightcolA}\par\vfill
    \usebox{\rightcolB}
  \end{minipage}

  \vspace{10pt}
  \begin{minipage}[t]{0.6355\textwidth}
    \vspace{0pt}
    \centering
    \includegraphics[width=\linewidth]{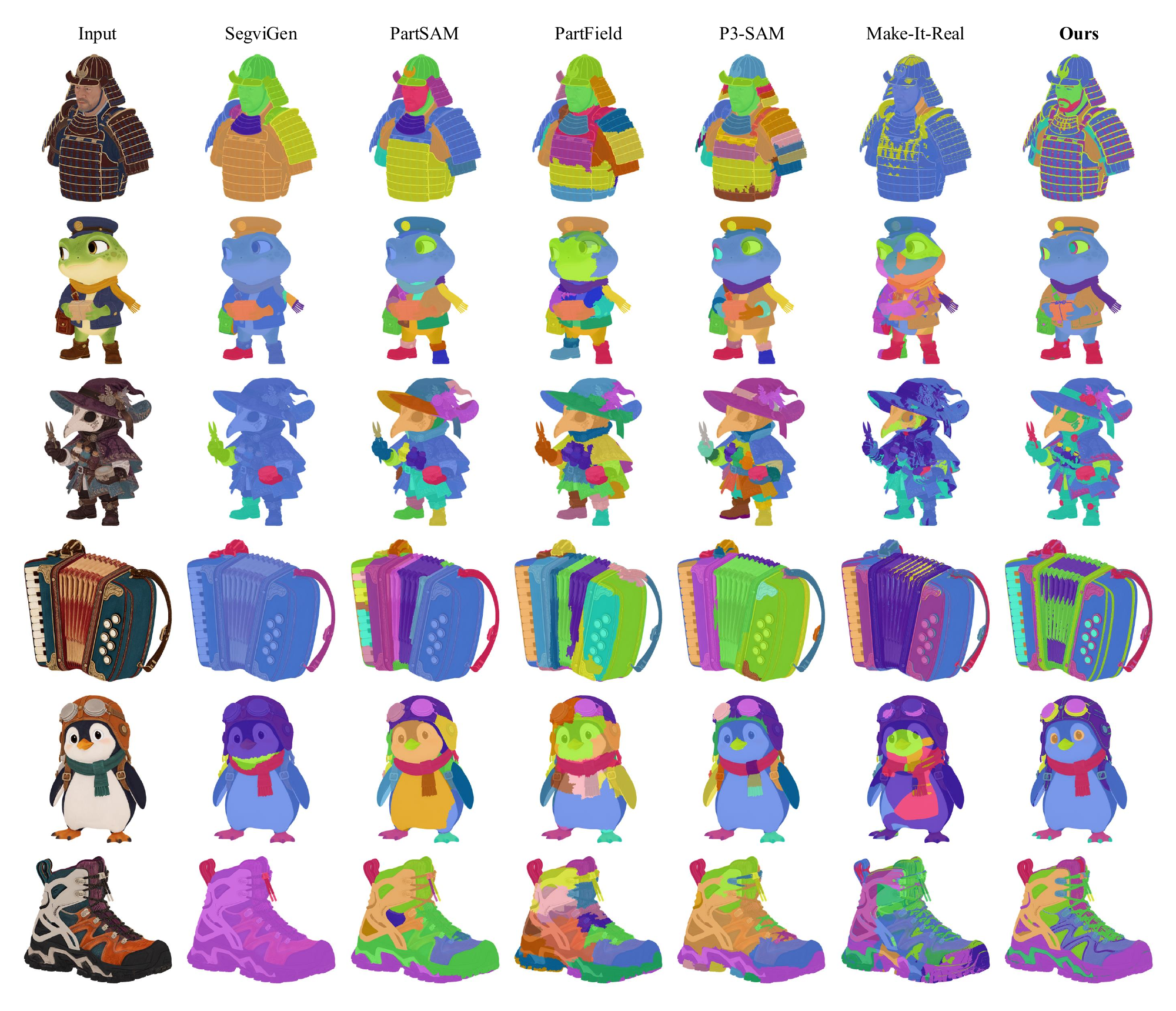}
    \captionof{figure}{Qualitative comparison on production assets with dense, high-resolution meshes.
    Each color denotes one material of our result; the regions of the part segmenters and Make-It-Real take the color of the material they overlap most under a one-to-one matching, and unmatched regions receive extra colors.
    Colors are blended over the original texture; surface not visible in the six views is filled by material completion.}
    \phantomsection
    \label{fig:qualitative_main}
  \end{minipage}\hfill
  \begin{minipage}[t]{0.3425\textwidth}
    \vspace{0pt}
    \centering
    \includegraphics[width=\linewidth]{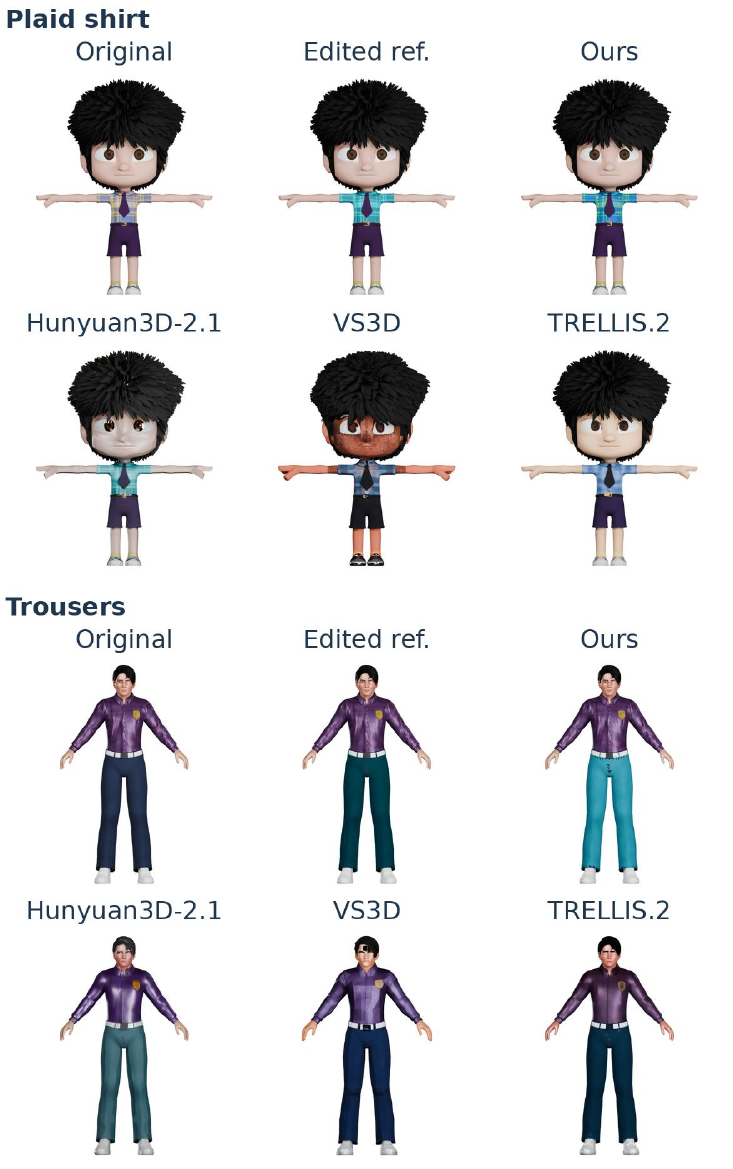}
    \captionof{figure}{Local material editing (recolor to saturated teal). Our agent edits only the target region; baselines regenerate the whole asset.}
    \phantomsection
    \label{fig:editing}
  \end{minipage}
\end{figure*}

\begin{figure*}[t]
  \centering
  \includegraphics[width=\linewidth]{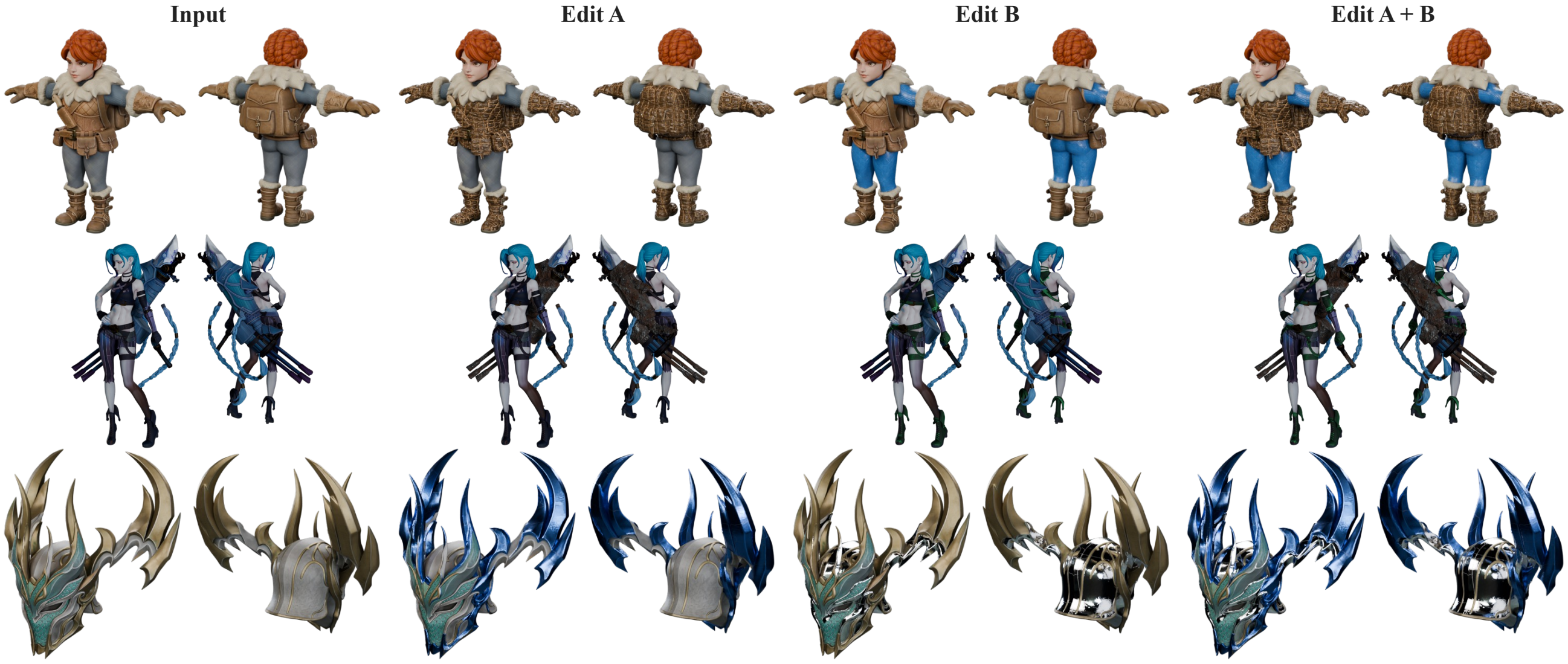}
  \caption{Material editing results including PBR editing and material retrieval.}
  \label{fig:how_edit}
\end{figure*}

\subsection{Experimental Setup}
\label{sec:exp_setup}

\mypara{Benchmark and metrics.}
We build a benchmark from TexVerse~\cite{zhang2025texverse} with 99 artist-authored 3D assets whose ground-truth material regions come from the artists' material slots.
\emph{Oracle accuracy/mIoU} relabels each predicted region with its majority ground-truth class to isolate segmentation quality from naming, and \emph{semantic accuracy/mIoU} maps predicted material names to the fixed 20 classes via an LLM for end-to-end evaluation.
\emph{Slot completeness} is the maximum fraction of each ground-truth slot covered by a single predicted region and penalizes over-fragmentation; \emph{region count} is a granularity reference.
Scores are averaged per asset, then across assets.

\mypara{Baselines.}
We compare against four 3D part segmenters (i.e., PartSAM~\cite{zhu2026partsam}, PartField~\cite{liu2025partfield}, P3-SAM~\cite{ma2025p3sam} and SegviGen~\cite{li2026segvigen}), the region-based material assignment method Make-It-Real~\cite{fang2024makeitreal} (GPT-6.1-sol as the VLM, our six canonical views), and Codex~\cite{openai2025codex} with VLMs.

\mypara{Implementation details.}
The agent uses GPT-6.1-sol as the VLM, with a budget of 160 agent turns, 16 segmentation calls and 6M input tokens per asset.

\subsection{Material Segmentation}
\label{sec:exp_results}

\mypara{Comparison with feed-forward methods.}
As shown in \cref{tab:main_results,fig:qualitative_texverse}, our method achieves the highest oracle mIoU (0.732), outperforming the strongest baseline PartSAM by 9.6 points, and leads in slot completeness (0.878) with fewer than half the regions (10.3 \vs 22.6).
Although PartSAM and PartField show high oracle accuracy, this stems from severe over-segmentation.
At a matched region count, the best baseline (PartField$@K_{\text{tree}}$) drops to 0.559 mIoU, 17.3 points below ours.
SegviGen under-segments by merging adjacent materials, while Make-It-Real produces fragmented regions.
Our method also leads in semantic accuracy (0.808) and mIoU (0.542).
Make-It-Real falls below the majority vote because its library lacks key classes like skin, hair, and eyes.
Our remaining semantic errors mostly combine correct boundaries with wrong names due to limited VLM vocabulary.
On high-resolution meshes (\cref{fig:qualitative_main}), part segmenters follow fixed geometric parts, while our method correctly separates distinct materials.

\paragraph{Comparison with general coding agents.}
We compare stock Codex against our harness on six TexVerse remesh assets with albedo-only input (\cref{tab:coding_agents}).
With closed-source backbones, Codex is already strong.
Four of the five reach 0.751--0.871 oracle mIoU in under 9 minutes, whereas Gemini-4-argon needs 39.5 minutes and 3.9M tokens.
With open-source backbones, Codex is slow and less accurate, requiring 20--52 minutes and 2.2--5.8M tokens to reach 0.481--0.732 mIoU, while DeepSeek-v4.1-flash fails to produce valid output.
In contrast, our harness runs every backbone in 5.6--12.5 minutes using at most 1.09M tokens.
It improves the four completed open-source runs by 0.012 to 0.220 mIoU, and enables DeepSeek-v4.1-flash to achieve 0.690 mIoU.
With closed-source backbones the two are comparable. Ours is higher with GPT-6.1-sol, GPT-6-astra and Opus5.5, while Codex is higher with Fable5.2 and Gemini-4-argon and faster with the GPT backbones.

\subsection{Material Editing}
\label{sec:exp_editing}

A fixed ten-asset recoloring diagnostic tests the local edits of \cref{sec:method_how}: PSNR/LPIPS~\cite{zhang2018unreasonable} measure non-target preservation, and CLIP~\cite{radford2021clip} measures target similarity.
Hunyuan3D-2.1~\cite{hunyuan2025hunyuan3d21}, VS3D~\cite{liu2026vs3d} and TRELLIS.2~\cite{xiang2025trellis2} receive the same edited frontal reference built from our predicted target regions, whereas our agent edits only that region.
Outside the target, our edits leave the asset almost unchanged (PSNR 41.88\,dB, LPIPS 0.052, against 19.73\,dB and 0.175 for the strongest baseline TRELLIS.2), with comparable target CLIP similarity (0.255 \vs 0.253 for Hunyuan3D-2.1); our agent yields evaluable outputs on eight of the ten assets (\cref{tab:editing}).
\cref{fig:editing} shows one case: Hunyuan3D-2.1 and VS3D alter non-target appearance (\eg skin and shorts), TRELLIS.2 preserves it but barely recolors the target, and our output keeps the non-target appearance, although imperfect region boundaries can still alter unintended texels.
\cref{fig:how_edit} further shows library, recolor and PBR edits applied to individual regions and to their combinations on the same asset.

\subsection{Ablation Studies}
\label{sec:exp_ablation}

\mypara{Segmenter fine-tuning.}
We evaluate our segmenter against the original SAM~3.1 on 1{,}536 DMS validation images~\cite{upchurch2022dms}.
Both models receive the same images and prompts, with up to 12 materials queried jointly.
The original SAM~3.1 uses our zero-initialized competition head.
Besides mIoU, we report the unknown rate, which is the fraction of annotated material pixels left unassigned.
As shown in \cref{tab:segmenter_dms}, fine-tuning raises mIoU from 0.715 to 0.872 at $2016 \times 2016$ input and from 0.693 to 0.838 at the native $1008 \times 1008$ resolution of SAM~3.1, and lowers the unknown rate from 15.2\% to 0.7\%: the independent masks of the original model leave many pixels unclaimed, whereas the fine-tuned model claims almost every pixel.
The gain grows with the number of materials in an image, from $+0.119$ mIoU for one or two materials to $+0.160$ for seven or more, where the original model drops to 0.704 while ours keeps 0.864, and the fine-tuned model is better on at least 94\% of the images in every group.

\subsection{Limitations}
\label{sec:limitations}

Our agent workflow enables adaptive granularity and iterative verification, which are absent in single-pass approaches.
Although we accelerate it through concurrent tool calls and replacing unnecessary neural operations with programmatic ones, the full pipeline still requires on the order of ten minutes per asset.
In the future, we plan to explore providing the agent with more powerful tools to further compress the workflow time.

%% file: sec/5_conclusion.tex
\section{Conclusion}
\label{sec: conclusion}

We presented an agent workflow that decides \emph{what} to segment, \emph{where} it lies on the mesh and \emph{how} it should look, on one shared representation of the asset.
Only one narrow skill is learned: a prompt-controllable single-view material segmenter fine-tuned from SAM~3.1.
Everything task-dependent is left to the agent, and pixel-level and multi-view work is delegated to tools, so even weaker open-source backbones can drive the workflow at a fraction of the time and tokens of a coding agent.
On TexVerse, it improves oracle mIoU over 3D part segmentation and region-based material assignment, and its regions support local edits that leave the rest of the asset untouched.
We hope that this decomposition, a narrow learned skill combined with an agent that reasons over a shared representation, extends to other region-level 3D tasks such as part-aware editing and physical property assignment.

%% file: sec/6_llm.tex
\section*{LLM Usage Statement}
The research idea and the method were conceived by the authors without the use of LLMs.
The authors used Claude (Opus~5.5, Sonnet~5.5, Opus~4.6) and Gemini (3.5-flash) as assistants in writing, literature search, and experimentation.
The LLMs were used to draft and revise text and the layouts of figures and tables, to help search and summarize related literature, and to help write and debug code for data processing, method implementation, evaluation, and rendering.
The authors led all of the above work, reviewed and revised all text, figures, code, and results, and take full responsibility for the content of the paper.

%% file: sec/X_suppl.tex
This supplementary material provides additional experimental protocols, qualitative comparisons, and implementation details:
\cref{sec:supp_editing} describes the material editing protocol and results,
\cref{sec:supp_setup} the benchmark, metrics and baselines,
\cref{sec:supp_completion} the material-label completion procedure,
\cref{sec:supp_qualitative} additional qualitative segmentation comparisons,
\cref{sec:supp_train} the segmenter training details,
\cref{sec:supp_ablation} the segmenter ablation by material count,
\cref{sec:supp_how} the appearance recipe details,
and \cref{sec:supp_related} additional related work.

\section{Material Editing Details}
\label{sec:supp_editing}

\mypara{Setup.}
We evaluate whether the predicted material regions support local appearance editing with the three operations of \cref{sec:supp_how}: texture editing, material retrieval and procedural effects.
For each editing task, an intent specifies a target component and a desired appearance; the agent receives the original asset, the predicted regions and the editing intent.
For baseline comparison, we evaluate local recoloring against Hunyuan3D-2.1~\cite{hunyuan2025hunyuan3d21}, VS3D~\cite{liu2026vs3d} and TRELLIS.2~\cite{xiang2025trellis2}.
The baselines receive an edited frontal reference constructed from our predicted target region by replacing its Lab chroma with the target color while preserving luminance, whereas our agent edits only the target region.

\mypara{Metrics.}
We render the original and edited assets from six orthographic views at $768\times768$ under consistent lighting and exposure.
\emph{Locality} is measured by PSNR and LPIPS~\cite{zhang2018unreasonable} over foreground pixels outside the target region.
\emph{Edit fidelity} is measured by CLIP~\cite{radford2021clip} similarity between the editing prompt and masked target crops, weighted by visible target area, and by its gain $\Delta$ relative to the original asset.

\mypara{Results.}
Our region-restricted editing achieves an outside-target PSNR of 41.88\,dB and LPIPS of 0.052, compared with 19.73\,dB and 0.175 for the strongest baseline TRELLIS.2, while maintaining comparable target CLIP similarity (0.255 for Ours versus 0.253 for Hunyuan3D-2.1).
Qualitatively, Hunyuan3D-2.1 and VS3D often alter non-target regions (\eg skin and clothing outside the target), and TRELLIS.2 preserves non-target appearance better but produces weaker target recoloring.
Our method preserves the non-target appearance while applying the requested edit to the target region.

\section{Benchmark, Metric and Baseline Details}
\label{sec:supp_setup}

\mypara{Benchmark.}
We build a benchmark from TexVerse~\cite{zhang2025texverse}, a collection of 99 artist-authored 3D assets with production-grade PBR textures.
Ground-truth material regions are derived from the artists' original material slots.
Each slot is labeled with one of 20 coarse material classes (\eg metal, fabric, leather, skin, hair, glass, wood) and verified manually; slots that mix multiple materials are excluded from scoring.

\mypara{Metrics.}
\emph{Oracle accuracy/mIoU} relabels each predicted region with its majority ground-truth class to isolate segmentation quality from naming, and \emph{semantic accuracy/mIoU} maps predicted material names to the 20 coarse classes via an LLM for end-to-end evaluation.
\emph{Slot completeness} measures the maximum fraction of each ground-truth slot covered by a single predicted region, penalizing over-fragmentation.
\emph{Region count} records the number of predicted regions as a granularity reference.
Scores are averaged per asset and then across assets.

\mypara{Baselines.}
We compare against four 3D part segmentation methods---PartSAM~\cite{zhu2026partsam}, PartField~\cite{liu2025partfield}, P3-SAM~\cite{ma2025p3sam} and SegviGen~\cite{li2026segvigen}---and one region-based material assignment method, Make-It-Real~\cite{fang2024makeitreal}.
All baselines receive the same input mesh; PartSAM and PartField use decimated meshes (50K and 200K faces respectively), and P3-SAM samples 100K points.
Make-It-Real uses our six canonical views.
Predicted labels are transferred to the original mesh by nearest-neighbor lookup on sampled face points after bounding-box normalization.

\mypara{Region-count alignment ($@K$).}
Part segmenters tend to over-segment: PartSAM predicts 22.6 regions on average versus 10.3 for ours.
To disentangle segmentation quality from granularity, we report an \emph{$@K$} variant for each baseline: its regions are greedily merged (the smallest region is absorbed into the neighbor sharing the longest boundary) until the count matches the number of material regions $K$ that our method predicts for that asset.
For PartField we additionally report \emph{$@K_{\text{tree}}$}, which cuts its agglomerative clustering tree at $K$ instead of post-hoc merging.

\section{Material-Label Completion}
\label{sec:supp_completion}

Multi-view fusion can leave surface regions unassigned when they are not observed in any rendered view.
Our completion step takes the partial material-label map in UV space and propagates labels from the surrounding labeled surface to unobserved regions while holding existing labels fixed.

\section{Additional Qualitative Segmentation Results}
\label{sec:supp_qualitative}

\begin{figure*}[p]
  \centering
  \includegraphics[width=\textwidth]{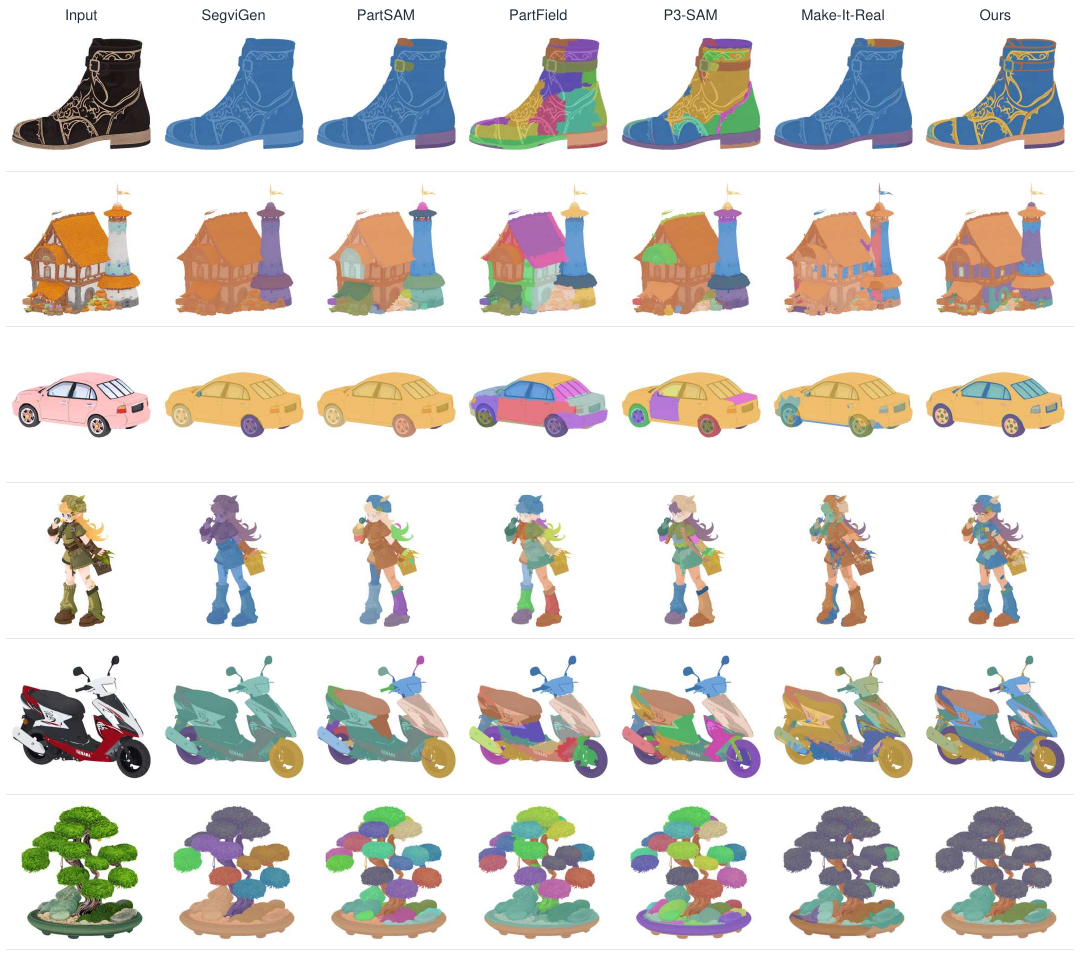}
  \caption{Additional qualitative material segmentation comparisons (1/2). Columns show the textured input, SegviGen, PartSAM, PartField, P3-SAM, Make-It-Real and our material segmentation. Colors are aligned by one-to-one surface-overlap matching for visualization.}
  \label{fig:supp_segmentation_1}
\end{figure*}

\begin{figure*}[p]
  \centering
  \includegraphics[width=\textwidth]{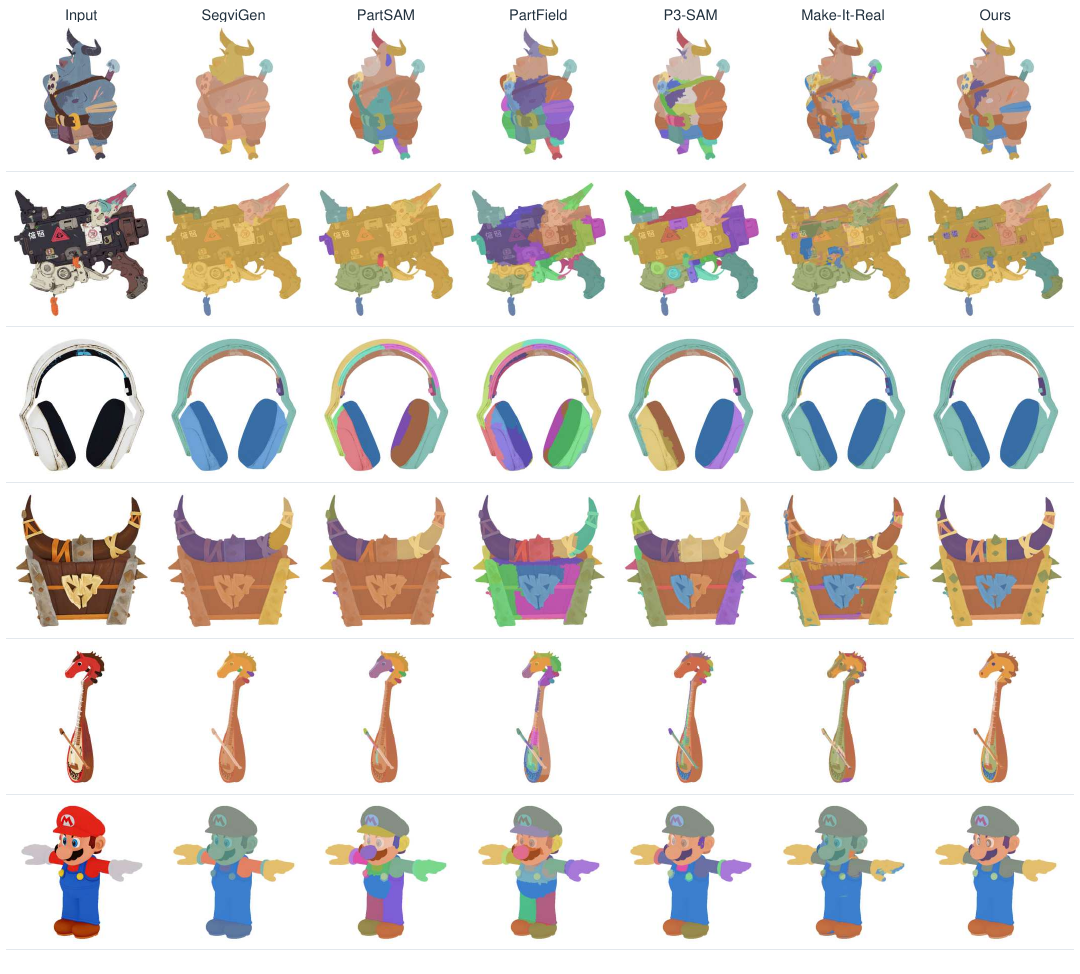}
  \caption{Additional qualitative material segmentation comparisons (2/2), using the same rendering and color-alignment protocol as \cref{fig:supp_segmentation_1}.}
  \label{fig:supp_segmentation_2}
\end{figure*}

\cref{fig:supp_segmentation_1,fig:supp_segmentation_2} show twelve additional textured assets comparing the five baselines of \cref{sec:supp_setup} with our material segmentation.
Every method is rendered from the same camera for each asset.
For visualization, baseline regions are matched one-to-one to our material colors by area-weighted surface overlap, and unmatched regions receive additional colors; we blend 75\% region color with 25\% original texture.

\section{Segmenter Training Details}
\label{sec:supp_train}

\mypara{Data.}
The training mixture contains 223{,}494 material targets: 43{,}946 from automatically annotated renderings and 179{,}548 from the DMS training split~\cite{upchurch2022dms}.
For DMS, we sample at most 16 positive prompt points per material, with any two points at least 32 pixels apart (long side normalized to 1024).

\mypara{Loss.}
Let $\ell_k(p)$ denote the competition logits over the background and the $K$ queried materials.
The training loss combines a pixel-wise cross-entropy over $\{0,\dots,K\}$, a soft Dice loss averaged over the classes present in the image, and an auxiliary binary cross-entropy term:
$\mathcal{L} = \mathcal{L}_{\text{CE}} + \mathcal{L}_{\text{Dice}} + 0.2\,\mathcal{L}_{\text{BCE}}$,
where $\mathcal{L}_{\text{BCE}}$ is applied to the per-material base logits $z_k$ to keep single-material predictions calibrated.
Unlabeled pixels are ignored in all terms.

\mypara{Optimization.}
We train at an input resolution of 2016 pixels with AdamW (weight decay 0.01) in bfloat16, using a learning rate of $2\times10^{-5}$ for the SAM~3.1 modules and $5\times10^{-4}$ for the dense competition head.
Each training image is queried with at most 12 materials; with probability 0.3, only a random subset of its materials is queried so that the segmenter observes varying numbers of competing materials.

\section{Segmenter Ablation by Number of Materials}
\label{sec:supp_ablation}

Grouping the 1{,}536 DMS validation images by the number of materials per image shows that the benefit of fine-tuning grows with material complexity.
The mIoU gain over SAM~3.1 increases from $+0.119$ on images with 1--2 materials to $+0.160$ on images with $\geq 7$ materials, where the original model drops to 0.704 while ours reaches 0.864.
Separating multiple adjacent materials in a single pass is the core setting targeted by the joint competition head.

\section{Appearance Recipe Details}
\label{sec:supp_how}

Given an editing intent, the agent checks whether the current hierarchy $\mathcal{T}$ and region bindings $B$ are sufficiently fine and refines them if needed; it then assigns an appearance recipe to each target region using three operations.

\mypara{Texture editing.}
The region keeps its original maps while adjusting their statistics: recoloring shifts the mean color toward a target while preserving relative shading and texture detail, and PBR adjustment updates metallic and roughness values.

\mypara{Material retrieval.}
The region is replaced by a tileable PBR material from an external library such as MatSynth~\cite{vecchio2024matsynth}.
The query combines the region's material category, a texture patch, and its color and PBR statistics.
Retrieved maps are tiled at a physical scale and color-matched to the original region, while non-tileable regions (\eg skin, hair and eyes) retain their original maps.

\mypara{Procedural effects.}
Procedural weathering layers (\eg rust, dirt, dust and scratches) are stacked on top of the region's texture using surface geometry cues such as crevices, upward-facing normals, convex edges and material boundaries, with optional emission or transparency layers.

\begin{figure*}[p]
  \centering
  \includegraphics[width=\textwidth]{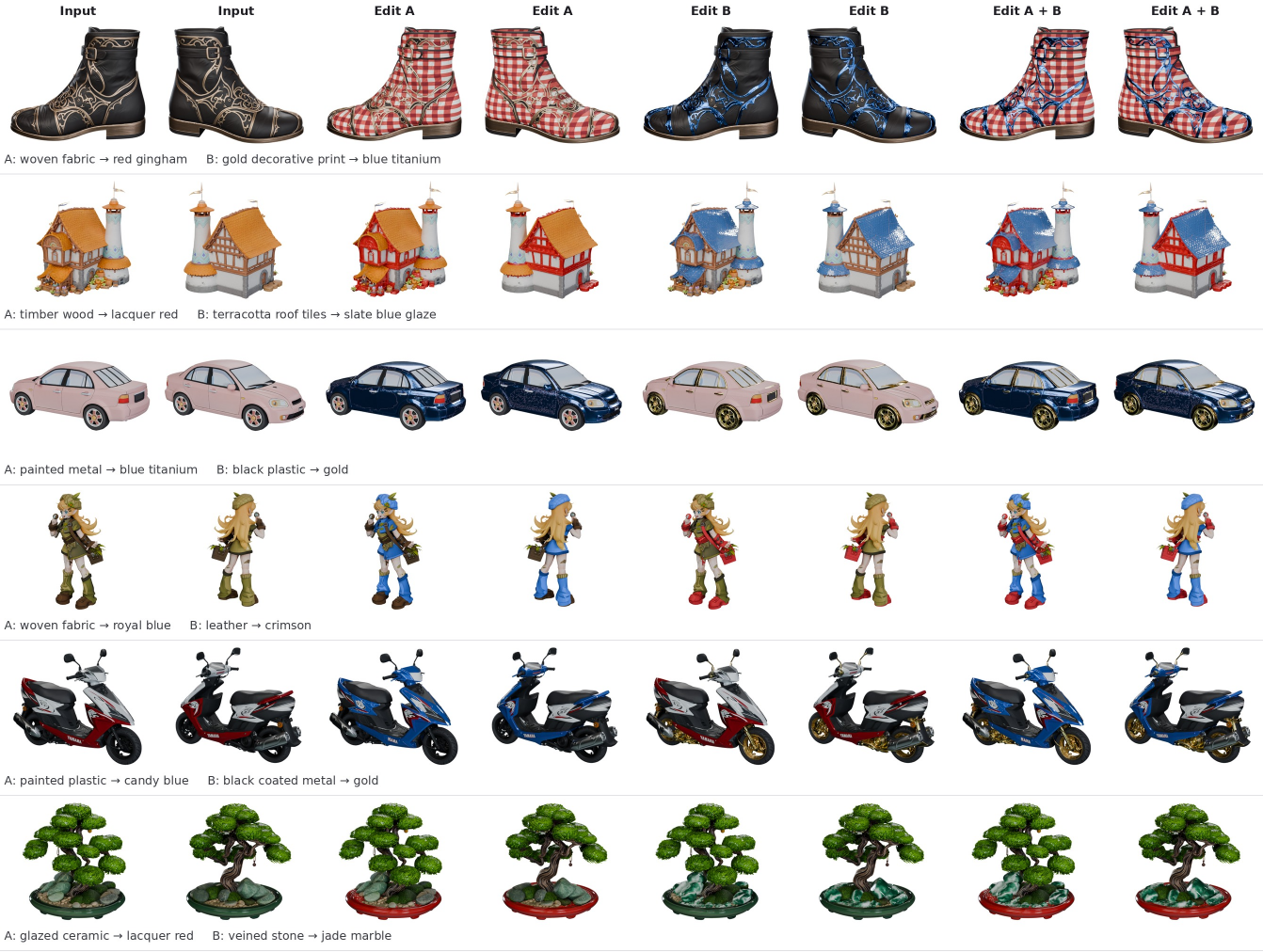}
  \caption{Additional qualitative material editing results (1/2). For each asset we show two views of the original input, two individual region edits (Edit A and Edit B), and their combination (Edit A + B) across PBR adjustment, recoloring, procedural pattern and library retrieval recipes.}
  \label{fig:supp_how_1}
\end{figure*}

\begin{figure*}[p]
  \centering
  \includegraphics[width=\textwidth]{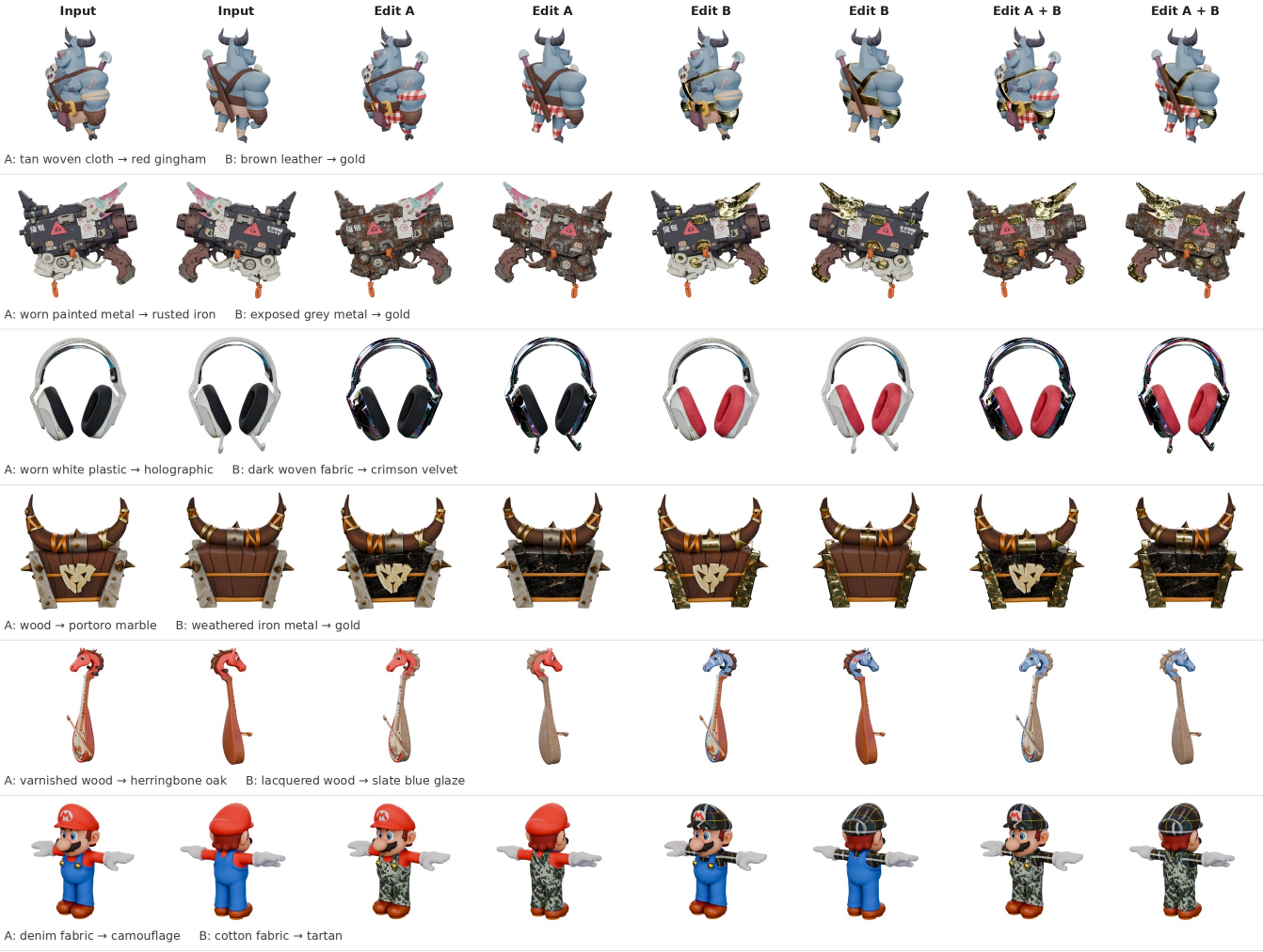}
  \caption{Additional qualitative material editing results (2/2), following the same two-view layout and recipe operations as \cref{fig:supp_how_1}.}
  \label{fig:supp_how_2}
\end{figure*}

The recipe is baked only into the texels of the target region.
If a rendered preview reveals a boundary error, the agent triggers local re-segmentation and rebuilds only the affected recipes, leaving regions outside the edit unchanged.
\cref{fig:supp_how_1,fig:supp_how_2} show qualitative appearance editing results on the twelve supplementary assets across PBR adjustments, recoloring, procedural patterns and library material retrieval, applied to individual material regions (Edit A, Edit B) and their combinations (Edit A + B).

\section{Additional Related Work}
\label{sec:supp_related}

\mypara{3D texture and material generation.}
Early text-driven texturing methods paint a mesh by iteratively inpainting rendered views with 2D diffusion models~\cite{richardson2023texture,chen2023text2tex,zeng2024paint3d}, while TEXGen~\cite{yu2024texgen} learns a diffusion model directly in UV space.
Recent PBR generation methods use optimization with geometry- and light-aware priors~\cite{zhang2024dreammat}, multi-view PBR diffusion~\cite{huang2025material,he2025materialmvp,hunyuan2025hunyuan3d21,zhu2026muma}, visual autoregressive models~\cite{fei2025pacture}, or feed-forward 3D Gaussian regression~\cite{xiong2025texgaussian}.
These methods produce a single set of baked texture maps for the whole object without exposing material regions, and are complementary shading backends for our region-structured workflow.

\mypara{LLM and VLM agents for 3D content.}
Language agents have been used to compose 3D scenes by writing procedural code~\cite{sun20253dgpt,hu2024scenecraft}.
BlenderAlchemy~\cite{huang2024blenderalchemy} iteratively edits Blender material node graphs using visual feedback from a VLM, and VLMaterial~\cite{li2025vlmaterial} fine-tunes a VLM to generate procedural material programs from images.
These agents reason well about material appearance, whereas our workflow couples semantic reasoning with promptable 2D segmentation and 3D surface lifting for local region-level editing.

%% file: main.bib
@misc{openai2025codex,
  author       = {{OpenAI}},
  title        = {Codex},
  year         = {2025},
  howpublished = {\url{https://chatgpt.com/codex/}},
}

@STRING{CVPR = {Proc. of the {IEEE/CVF} Conference on Computer Vision and Pattern Recognition (CVPR)}}

@STRING{ECCV = {Proc. of European Conference on Computer Vision (ECCV)}}

@STRING{ICCV = {Proc. of {IEEE/CVF} International Conference on Computer Vision (ICCV)}}

@STRING{NIPS = {Proc. of Advances in Neural Information Processing Systems (NeurIPS)}}

@STRING{ICML = {Proc. of International Conference on Machine Learning (ICML)}}

@STRING{TIP = {{IEEE} Transactions on Image Processing (TIP)}}

@STRING{SIGGRAPHc = {Proc. of ACM SIGGRAPH (Conference Papers)}}

@STRING{SIGGRAPHTOG = {ACM Transactions on Graphics (Proc. of ACM SIGGRAPH)}}

@STRING{SIGGRAPHTOGa = {ACM Transactions on Graphics (Proc. of ACM SIGGRAPH Asia)}}

@STRING{ICLR = {Proc. of International Conference on Learning Representations (ICLR)}}

@misc{fei2025pacture,
  author       = {Fan Fei and
                  Jiajun Tang and
                  Fei-Peng Tian and
                  Boxin Shi and
                  Ping Tan},
  title        = {{PacTure}: Efficient {PBR} Texture Generation on Packed Views with Visual Autoregressive Models},
  archivePrefix= {arXiv},
  year         = {2025},
  eprint       = {2505.22394},
  howpublished = {arXiv preprint arXiv:2505.22394},
  note         = {Accepted for publication in Computational Visual Media, February 2026},
}

@inproceedings{wu2026matmart,
  author       = {Xiuchao Wu and
                  Pengfei Zhu and
                  Jiangjing Lyu and
                  Xinguo Liu and
                  Jie Guo and
                  Yanwen Guo and
                  Weiwei Xu and
                  Chengfei Lyu},
  title        = {{MatMart}: Material Reconstruction of {3D} Objects via Diffusion},
  booktitle    = CVPR,
  pages        = {2336--2345},
  year         = {2026},
}

@inproceedings{langsteiner2026matspray,
  author       = {Philipp Langsteiner and
                  Jan-Niklas Dihlmann and
                  Hendrik Lensch},
  title        = {{MatSpray}: Fusing {2D} Material World Knowledge on {3D} Geometry},
  booktitle    = CVPR,
  pages        = {22615--22625},
  year         = {2026},
}

@article{zhang2024dreammat,
  author       = {Yuqing Zhang and
                  Yuan Liu and
                  Zhiyu Xie and
                  Lei Yang and
                  Zhongyuan Liu and
                  Mengzhou Yang and
                  Runze Zhang and
                  Qilong Kou and
                  Cheng Lin and
                  Wenping Wang and
                  Xiaogang Jin},
  title        = {{DreamMat}: High-quality {PBR} Material Generation with Geometry- and Light-aware Diffusion Models},
  journal      = SIGGRAPHTOG,
  volume       = {43},
  number       = {4},
  year         = {2024},
}

@inproceedings{huang2025material,
  author       = {Xin Huang and
                  Tengfei Wang and
                  Ziwei Liu and
                  Qing Wang},
  title        = {Material Anything: Generating Materials for Any {3D} Object via Diffusion},
  booktitle    = CVPR,
  pages        = {26556--26565},
  year         = {2025},
}

@inproceedings{he2025materialmvp,
  author       = {Zebin He and
                  Mingxin Yang and
                  Shuhui Yang and
                  Yixuan Tang and
                  Tao Wang and
                  Kaihao Zhang and
                  Guanying Chen and
                  Yuhong Liu and
                  Jie Jiang and
                  Chunchao Guo and
                  Wenhan Luo},
  title        = {{MaterialMVP}: Illumination-Invariant Material Generation via Multi-View {PBR} Diffusion},
  booktitle    = ICCV,
  pages        = {26294--26305},
  year         = {2025},
}

@article{zhu2026muma,
  author       = {Lingting Zhu and
                  Jingrui Ye and
                  Runze Zhang and
                  Zeyu Hu and
                  Yingda Yin and
                  Lanjiong Li and
                  Jinnan Chen and
                  Shengju Qian and
                  Xin Wang and
                  Qingmin Liao and
                  Lequan Yu},
  title        = {{MuMA}: {3D} {PBR} Texturing via Multi-Channel Multi-View Generation and Albedo Post-Processing},
  journal      = TIP,
  volume       = {35},
  pages        = {4536--4546},
  year         = {2026},
}

@inproceedings{xiong2025texgaussian,
  author       = {Bojun Xiong and
                  Jialun Liu and
                  Jiakui Hu and
                  Chenming Wu and
                  Jinbo Wu and
                  Xing Liu and
                  Chen Zhao and
                  Errui Ding and
                  Zhouhui Lian},
  title        = {{TexGaussian}: Generating High-quality {PBR} Material via Octree-based {3D} {Gaussian} Splatting},
  booktitle    = CVPR,
  pages        = {551--561},
  year         = {2025},
}

@inproceedings{collins2022abo,
  author       = {Jasmine Collins and
                  Shubham Goel and
                  Kenan Deng and
                  Achleshwar Luthra and
                  Leon Xu and
                  Erhan Gundogdu and
                  Xi Zhang and
                  Tomas F. Yago Vicente and
                  Thomas Dideriksen and
                  Himanshu Arora and
                  Matthieu Guillaumin and
                  Jitendra Malik},
  title        = {{ABO}: Dataset and Benchmarks for Real-World {3D} Object Understanding},
  booktitle    = CVPR,
  pages        = {21126--21136},
  year         = {2022},
}

@inproceedings{vecchio2024matsynth,
  author       = {Giuseppe Vecchio and
                  Valentin Deschaintre},
  title        = {{MatSynth}: A Modern {PBR} Materials Dataset},
  booktitle    = CVPR,
  pages        = {22109--22118},
  year         = {2024},
}

@inproceedings{radford2021clip,
  author       = {Alec Radford and
                  Jong Wook Kim and
                  Chris Hallacy and
                  Aditya Ramesh and
                  Gabriel Goh and
                  Sandhini Agarwal and
                  Girish Sastry and
                  Amanda Askell and
                  Pamela Mishkin and
                  Jack Clark and
                  Gretchen Krueger and
                  Ilya Sutskever},
  title        = {Learning Transferable Visual Models From Natural Language Supervision},
  booktitle    = ICML,
  pages        = {8748--8763},
  year         = {2021},
}

@inproceedings{zhang2018unreasonable,
  author       = {Richard Zhang and
                  Phillip Isola and
                  Alexei A. Efros and
                  Eli Shechtman and
                  Oliver Wang},
  title        = {The Unreasonable Effectiveness of Deep Features as a Perceptual Metric},
  booktitle    = CVPR,
  pages        = {586--595},
  year         = {2018},
}

@inproceedings{richardson2023texture,
  author       = {Elad Richardson and
                  Gal Metzer and
                  Yuval Alaluf and
                  Raja Giryes and
                  Daniel Cohen-Or},
  title        = {{TEXTure}: Text-Guided Texturing of {3D} Shapes},
  booktitle    = SIGGRAPHc,
  year         = {2023},
}

@inproceedings{chen2023text2tex,
  author       = {Dave Zhenyu Chen and
                  Yawar Siddiqui and
                  Hsin-Ying Lee and
                  Sergey Tulyakov and
                  Matthias Nie{\ss}ner},
  title        = {{Text2Tex}: Text-driven Texture Synthesis via Diffusion Models},
  booktitle    = ICCV,
  year         = {2023},
}

@inproceedings{zeng2024paint3d,
  author       = {Xianfang Zeng and
                  Xin Chen and
                  Zhongqi Qi and
                  Wen Liu and
                  Zibo Zhao and
                  Zhibin Wang and
                  Bin Fu and
                  Yong Liu and
                  Gang Yu},
  title        = {{Paint3D}: Paint Anything {3D} with Lighting-Less Texture Diffusion Models},
  booktitle    = CVPR,
  year         = {2024},
}

@article{yu2024texgen,
  author       = {Xin Yu and
                  Ze Yuan and
                  Yuan-Chen Guo and
                  Ying-Tian Liu and
                  JianHui Liu and
                  Yangguang Li and
                  Yan-Pei Cao and
                  Ding Liang and
                  Xiaojuan Qi},
  title        = {{TEXGen}: a Generative Diffusion Model for Mesh Textures},
  journal      = SIGGRAPHTOGa,
  volume       = {43},
  number       = {6},
  pages        = {213:1--213:14},
  year         = {2024},
}

@misc{hunyuan2025hunyuan3d21,
  author       = {{Team Hunyuan3D} and
                  Shuhui Yang and
                  Mingxin Yang and
                  Yifei Feng and
                  Xin Huang and
                  Sheng Zhang and
                  Zebin He and
                  others},
  title        = {{Hunyuan3D} 2.1: From Images to High-Fidelity {3D} Assets with Production-Ready {PBR} Material},
  archivePrefix= {arXiv},
  year         = {2025},
  eprint       = {2506.15442},
  howpublished = {arXiv preprint arXiv:2506.15442},
}

@article{zhang2024clay,
  author       = {Longwen Zhang and
                  Ziyu Wang and
                  Qixuan Zhang and
                  Qiwei Qiu and
                  Anqi Pang and
                  Haoran Jiang and
                  Wei Yang and
                  Lan Xu and
                  Jingyi Yu},
  title        = {{CLAY}: A Controllable Large-scale Generative Model for Creating High-quality {3D} Assets},
  journal      = SIGGRAPHTOG,
  volume       = {43},
  number       = {4},
  pages        = {120:1--120:20},
  year         = {2024},
}

@inproceedings{zhu2026partsam,
  author       = {Zhe Zhu and
                  Le Wan and
                  Rui Xu and
                  Yiheng Zhang and
                  Honghua Chen and
                  Zhiyang Dou and
                  Cheng Lin and
                  Yuan Liu and
                  Mingqiang Wei},
  title        = {{PartSAM}: A Scalable Promptable Part Segmentation Model Trained on Native {3D} Data},
  booktitle    = ICLR,
  year         = {2026},
}

@article{li2026segvigen,
  author       = {Lin Li and
                  Haoran Feng and
                  Zehuan Huang and
                  Haohua Chen and
                  Wenbo Nie and
                  Shaohua Hou and
                  Keqing Fan and
                  Pan Hu and
                  Sheng Wang and
                  Buyu Li and
                  Lu Sheng},
  title        = {{SegviGen}: Repurposing {3D} Generative Model for Part Segmentation},
  journal      = SIGGRAPHTOG,
  volume       = {45},
  number       = {4},
  pages        = {68:1--68:12},
  year         = {2026},
  doi          = {10.1145/3811399},
}

@misc{zhang2025texverse,
  author       = {Yibo Zhang and
                  Li Zhang and
                  Rui Ma and
                  Nan Cao},
  title        = {{TexVerse}: A Universe of {3D} Objects with High-Resolution Textures},
  archivePrefix= {arXiv},
  year         = {2025},
  eprint       = {2508.10868},
  howpublished = {arXiv preprint arXiv:2508.10868},
}

@inproceedings{xiang2025trellis,
  author       = {Jianfeng Xiang and
                  Zelong Lv and
                  Sicheng Xu and
                  Yu Deng and
                  Ruicheng Wang and
                  Bowen Zhang and
                  Dong Chen and
                  Xin Tong and
                  Jiaolong Yang},
  title        = {Structured {3D} Latents for Scalable and Versatile {3D} Generation},
  booktitle    = CVPR,
  pages        = {21469--21480},
  year         = {2025},
}

@misc{zhao2025hunyuan3d20,
  author       = {Zibo Zhao and
                  Zeqiang Lai and
                  Qingxiang Lin and
                  Yunfei Zhao and
                  Haolin Liu and
                  Shuhui Yang and
                  Yifei Feng and
                  Mingxin Yang and
                  Sheng Zhang and
                  Xianghui Yang and
                  Huiwen Shi and
                  others},
  title        = {{Hunyuan3D} 2.0: Scaling Diffusion Models for High Resolution Textured {3D} Assets Generation},
  archivePrefix= {arXiv},
  year         = {2025},
  eprint       = {2501.12202},
  howpublished = {arXiv preprint arXiv:2501.12202},
}

@misc{li2025step1x3d,
  author       = {Weiyu Li and
                  Xuanyang Zhang and
                  Zheng Sun and
                  Di Qi and
                  Hao Li and
                  Wei Cheng and
                  Weiwei Cai and
                  Shihao Wu and
                  Jiarui Liu and
                  Zihao Wang and
                  Xiao Chen and
                  Feipeng Tian and
                  Jianxiong Pan and
                  Zeming Li and
                  Gang Yu and
                  Xiangyu Zhang and
                  Daxin Jiang and
                  Ping Tan},
  title        = {{Step1X-3D}: Towards High-Fidelity and Controllable Generation of Textured {3D} Assets},
  archivePrefix= {arXiv},
  year         = {2025},
  eprint       = {2505.07747},
  howpublished = {arXiv preprint arXiv:2505.07747},
}

@inproceedings{xiang2025trellis2,
  author       = {Jianfeng Xiang and
                  Xiaoxue Chen and
                  Sicheng Xu and
                  Ruicheng Wang and
                  Zelong Lv and
                  Yu Deng and
                  Hongyuan Zhu and
                  Yue Dong and
                  Hao Zhao and
                  Nicholas Jing Yuan and
                  Jiaolong Yang},
  title        = {Native and Compact Structured Latents for {3D} Generation},
  booktitle    = CVPR,
  pages        = {14419--14429},
  year         = {2026},
}

@inproceedings{liu2026vs3d,
  author       = {Hao Liu and
                  Yuxuan Lin and
                  Jingfeng Guo and
                  Ruihang Chu and
                  Junjie Wang and
                  Ruotong Li and
                  Yujiu Yang},
  title        = {Velocity-Space {3D} Asset Editing},
  booktitle    = NIPS,
  year         = {2026},
  note         = {Accepted; arXiv:2605.07385},
}

@inproceedings{fang2024makeitreal,
  author       = {Ye Fang and
                  Zeyi Sun and
                  Tong Wu and
                  Jiaqi Wang and
                  Ziwei Liu and
                  Gordon Wetzstein and
                  Dahua Lin},
  title        = {{Make-It-Real}: Unleashing Large Multimodal Model for Painting {3D} Objects with Realistic Materials},
  booktitle    = NIPS,
  year         = {2024},
}

@inproceedings{zhang2024mapa,
  author       = {Shangzhan Zhang and
                  Sida Peng and
                  Tao Xu and
                  Yuanbo Yang and
                  Tianrun Chen and
                  Nan Xue and
                  Yujun Shen and
                  Hujun Bao and
                  Ruizhen Hu and
                  Xiaowei Zhou},
  title        = {{MaPa}: Text-driven Photorealistic Material Painting for {3D} Shapes},
  booktitle    = SIGGRAPHc,
  year         = {2024},
}

@inproceedings{xu2025gaussianproperty,
  author       = {Xinli Xu and
                  Wenhang Ge and
                  Dicong Qiu and
                  ZhiFei Chen and
                  Dongyu Yan and
                  Zhuoyun Liu and
                  Haoyu Zhao and
                  Hanfeng Zhao and
                  Shunsi Zhang and
                  Junwei Liang and
                  Ying-Cong Chen},
  title        = {{GaussianProperty}: Integrating Physical Properties to {3D} {Gaussians} with {LMMs}},
  booktitle    = ICCV,
  pages        = {7231--7240},
  year         = {2025},
}

@article{bell2013opensurfaces,
  author       = {Sean Bell and
                  Paul Upchurch and
                  Noah Snavely and
                  Kavita Bala},
  title        = {{OpenSurfaces}: A Richly Annotated Catalog of Surface Appearance},
  journal      = SIGGRAPHTOG,
  volume       = {32},
  number       = {4},
  year         = {2013},
}

@inproceedings{bell2015minc,
  author       = {Sean Bell and
                  Paul Upchurch and
                  Noah Snavely and
                  Kavita Bala},
  title        = {Material Recognition in the Wild with the {Materials in Context Database}},
  booktitle    = CVPR,
  year         = {2015},
}

@inproceedings{upchurch2022dms,
  author       = {Paul Upchurch and
                  Ransen Niu},
  title        = {A Dense Material Segmentation Dataset for Indoor and Outdoor Scene Parsing},
  booktitle    = ECCV,
  year         = {2022},
}

@inproceedings{ramanathan2023paco,
  author       = {Vignesh Ramanathan and
                  Anmol Kalia and
                  Vladan Petrovic and
                  Yi Wen and
                  Baixue Zheng and
                  Baishan Guo and
                  Rui Wang and
                  Aaron Marquez and
                  Rama Kovvuri and
                  Abhishek Kadian and
                  Amir Mousavi and
                  Yiwen Song and
                  Abhimanyu Dubey and
                  Dhruv Mahajan},
  title        = {{PACO}: Parts and Attributes of Common Objects},
  booktitle    = CVPR,
  year         = {2023},
}

@inproceedings{sharma2023materialistic,
  author       = {Prafull Sharma and
                  Julien Philip and
                  Micha{\"e}l Gharbi and
                  William T. Freeman and
                  Fredo Durand and
                  Valentin Deschaintre},
  title        = {{Materialistic}: Selecting Similar Materials in Images},
  booktitle    = SIGGRAPHc,
  year         = {2023},
}

@inproceedings{kirillov2023sam,
  author       = {Alexander Kirillov and
                  Eric Mintun and
                  Nikhila Ravi and
                  Hanzi Mao and
                  Chloe Rolland and
                  Laura Gustafson and
                  Tete Xiao and
                  Spencer Whitehead and
                  Alexander C. Berg and
                  Wan-Yen Lo and
                  Piotr Doll{\'a}r and
                  Ross Girshick},
  title        = {{Segment Anything}},
  booktitle    = ICCV,
  year         = {2023},
}

@inproceedings{ravi2025sam2,
  author       = {Nikhila Ravi and
                  Valentin Gabeur and
                  Yuan-Ting Hu and
                  Ronghang Hu and
                  Chaitanya Ryali and
                  Tengyu Ma and
                  Haitham Khedr and
                  Roman R{\"a}dle and
                  Chloe Rolland and
                  Laura Gustafson and
                  Eric Mintun and
                  Junting Pan and
                  Kalyan Vasudev Alwala and
                  Nicolas Carion and
                  Chao-Yuan Wu and
                  Ross Girshick and
                  Piotr Doll{\'a}r and
                  Christoph Feichtenhofer},
  title        = {{SAM} 2: {Segment Anything} in Images and Videos},
  booktitle    = ICLR,
  year         = {2025},
}

@misc{carion2025sam3,
  author       = {Nicolas Carion and
                  Laura Gustafson and
                  Yuan-Ting Hu and
                  Shoubhik Debnath and
                  Ronghang Hu and
                  Didac Suris and
                  Chaitanya Ryali and
                  Kalyan Vasudev Alwala and
                  Haitham Khedr and
                  others},
  title        = {{SAM} 3: {Segment Anything} with Concepts},
  archivePrefix= {arXiv},
  year         = {2025},
  eprint       = {2511.16719},
  howpublished = {arXiv preprint arXiv:2511.16719},
}

@inproceedings{liao2026dcrsam,
  author       = {Wenbin Liao and
                  Hao Zhu and
                  Yike Ma and
                  Hao Jiang and
                  Feng Dai},
  title        = {Efficient {SAM3} Adaptation for Multi-Class Semantic Segmentation via Dense Competitive Representations},
  booktitle    = NIPS,
  year         = {2026},
}

@inproceedings{mo2019partnet,
  author       = {Kaichun Mo and
                  Shilin Zhu and
                  Angel X. Chang and
                  Li Yi and
                  Subarna Tripathi and
                  Leonidas J. Guibas and
                  Hao Su},
  title        = {{PartNet}: A Large-Scale Benchmark for Fine-Grained and Hierarchical Part-Level {3D} Object Understanding},
  booktitle    = CVPR,
  year         = {2019},
}

@inproceedings{liu2023partslip,
  author       = {Minghua Liu and
                  Yinhao Zhu and
                  Hong Cai and
                  Shizhong Han and
                  Zhan Ling and
                  Fatih Porikli and
                  Hao Su},
  title        = {{PartSLIP}: Low-Shot Part Segmentation for {3D} Point Clouds via Pretrained Image-Language Models},
  booktitle    = CVPR,
  year         = {2023},
}

@misc{yang2024sampart3d,
  author       = {Yunhan Yang and
                  Yukun Huang and
                  Yuan-Chen Guo and
                  Liangjun Lu and
                  Xiaoyang Wu and
                  Edmund Y. Lam and
                  Yan-Pei Cao and
                  Xihui Liu},
  title        = {{SAMPart3D}: Segment Any Part in {3D} Objects},
  archivePrefix= {arXiv},
  year         = {2024},
  eprint       = {2411.07184},
  howpublished = {arXiv preprint arXiv:2411.07184},
}

@inproceedings{liu2025partfield,
  author       = {Minghua Liu and
                  Mikaela Angelina Uy and
                  Donglai Xiang and
                  Hao Su and
                  Sanja Fidler and
                  Nicholas Sharp and
                  Jun Gao},
  title        = {{PartField}: Learning {3D} Feature Fields for Part Segmentation and Beyond},
  booktitle    = ICCV,
  pages        = {9704--9715},
  year         = {2025},
}

@misc{ma2025p3sam,
  author       = {Changfeng Ma and
                  Yang Li and
                  Xinhao Yan and
                  Jiachen Xu and
                  Yunhan Yang and
                  Chunshi Wang and
                  Zibo Zhao and
                  Yanwen Guo and
                  Zhuo Chen and
                  Chunchao Guo},
  title        = {{P3-SAM}: Native {3D} Part Segmentation},
  archivePrefix= {arXiv},
  year         = {2025},
  eprint       = {2509.06784},
  howpublished = {arXiv preprint arXiv:2509.06784},
}

@inproceedings{sun20253dgpt,
  author       = {Chunyi Sun and
                  Junlin Han and
                  Weijian Deng and
                  Xinlong Wang and
                  Zishan Qin and
                  Stephen Gould},
  title        = {{3D-GPT}: Procedural {3D} Modeling with Large Language Models},
  booktitle    = {Proc. of International Conference on {3D} Vision (3DV)},
  year         = {2025},
}

@inproceedings{hu2024scenecraft,
  author       = {Ziniu Hu and
                  Ahmet Iscen and
                  Aashi Jain and
                  Thomas Kipf and
                  Yisong Yue and
                  David A. Ross and
                  Cordelia Schmid and
                  Alireza Fathi},
  title        = {{SceneCraft}: An {LLM} Agent for Synthesizing {3D} Scenes as {Blender} Code},
  booktitle    = ICML,
  year         = {2024},
}

@inproceedings{huang2024blenderalchemy,
  author       = {Ian Huang and
                  Guandao Yang and
                  Leonidas Guibas},
  title        = {{BlenderAlchemy}: Editing {3D} Graphics with Vision-Language Models},
  booktitle    = ECCV,
  pages        = {297--314},
  year         = {2024},
}

@inproceedings{li2025vlmaterial,
  author       = {Beichen Li and
                  Rundi Wu and
                  Armando Solar-Lezama and
                  Changxi Zheng and
                  Liang Shi and
                  Bernd Bickel and
                  Wojciech Matusik},
  title        = {{VLMaterial}: Procedural Material Generation with Large Vision-Language Models},
  booktitle    = ICLR,
  year         = {2025},
}
